\documentclass{article}

\usepackage{lmodern}
\usepackage{microtype}
\usepackage{graphicx}
\usepackage{tikz}
\usepackage{colortbl}
\usepackage{tabularx}
\usepackage{longtable}
\definecolor{geInk}{HTML}{193344}
\definecolor{geSpoon}{HTML}{9B420C}
\definecolor{geFork}{HTML}{00655F}
\definecolor{geWarm}{HTML}{FFF0DE}
\definecolor{geCool}{HTML}{DFF3EF}
\definecolor{geDrawer}{HTML}{59369F}
\definecolor{geLilac}{HTML}{F0EAFE}
\definecolor{geFail}{HTML}{AD2D3E}
\usepackage{subcaption}
\usepackage{booktabs} % for professional tables

\usepackage{hyperref}

\usepackage[preprint]{icml2027}

\usepackage{amsmath}
\usepackage{amssymb}
\usepackage{mathtools}
\usepackage{amsthm}

\newcommand{\SR}{\ensuremath{\mathrm{SR}}}

\usepackage[capitalize,noabbrev]{cleveref}

\theoremstyle{plain}

\theoremstyle{definition}

\theoremstyle{remark}

\usepackage[textsize=tiny]{todonotes}

\icmltitlerunning{RoGE: Benchmarking Robot Adaptation in a Changing World}

\begin{document}

\twocolumn[
  \icmltitle{RoGE: Benchmarking Robot Adaptation in a Changing World}

  % the [accepted] option to the icml2027 package.


  \icmlsetsymbol{equal}{*}

  \begin{icmlauthorlist}
    \icmlauthor{Xuanya Zhu}{1}
    \icmlauthor{Feifan Song}{1}
    \icmlauthor{Wenqing Wang}{1}
    \icmlauthor{Haosen Yang}{2}
    \icmlauthor{Da Li}{3}
    \icmlauthor{Xiatian Zhu}{1}
  \end{icmlauthorlist}

  \icmlaffiliation{1}{University of Surrey}
  \icmlaffiliation{2}{Imperial College London}
  \icmlaffiliation{3}{University of York}

  \icmlcorrespondingauthor{Da Li}{d.li@york.ac.uk}
  \icmlcorrespondingauthor{Xiatian Zhu}{xiatian.zhu@surrey.ac.uk}

   \icmlkeywords{Robotics, World Model, Benchmarks}
   
  \vskip 0.3in
]



\printAffiliationsAndNotice{}  % no special notice (required even if empty)

\begin{abstract}
A longstanding goal of robotics is to develop intelligent systems that operate autonomously in a complex and ever-changing world.
As a task unfolds, users may revise their instructions, rendering previously completed work unnecessary, while changes in the physical environment may help or hinder progress.
We argue that a hallmark of robotic intelligence is the ability to interpret these changes and determine which actions to preserve, revise, or abandon.
Benchmarks increasingly evaluate robots under changing conditions, yet few systematically examine how goals and environmental changes interact during execution.
To bridge this gap, we introduce \textbf{RoGE} (\underline{Ro}bot Adaptation to Changing \underline{G}oals and \underline{E}nvironments), a comprehensive system-level benchmark.
From a shared prefix of each robot’s own execution, we cross original and revised goals with different environmental conditions to assess \emph{goal understanding}, \emph{environmental awareness}, and \emph{goal--environment adaptation}.
Extensive evaluations reveal that frontier vision-language-action and world-action models struggle to follow revised instructions and perform substantially worse when environmental changes invalidate previously successful actions. 
Even models that handle each change separately can fail when a revised goal makes a previously unnecessary adjustment essential.
An agentic system shows considerable potential, albeit at substantial inference cost.
\href{https://12xyzz.github.io/RoGE/}{Project~page} and \href{https://github.com/12xyzz/RoGE}{code}.

\end{abstract}

\section{Introduction}
\label{sec:intro}
% !TeX root = ../paper.tex
A longstanding ambition of robotics is to deploy intelligent systems that can operate autonomously in everyday environments.
Yet the world rarely stands still while a robot acts.
A household instruction can take seconds to give and dozens of actions to carry out.
In the meantime, the person giving the instruction may change their mind, and events beyond the robot's control may alter its surroundings.
Whether a robot relies on a vision-language-action model (VLA) \citep{kim2024openvla}, a world-action model (WAM) \citep{ye2026world}, or an agentic system capable of planning and reasoning \citep{huang2022inner,bagherieh2026agentic}, it faces a common challenge.
Which parts of its plan still serve the~current~goal?

Consider a cook asking a robot to put a spoon in the top drawer and close it.
The robot pulls the drawer open.
Just as it releases the handle, the drawer slides shut.
Should the robot reopen it?
With the spoon still on the counter, the answer seems obvious.
But suppose the cook has just said, ``Leave the spoon there. Put the fork on the placemat and keep the drawer closed.''
Had the drawer remained open, the robot would now need to close it without putting the spoon inside.
\emph{The very event that interrupted the original task has now completed part of the revised one.}

This dependence on the current goal is fundamental to human motor control \citep{diedrichsen2009reversal}.
We argue that this principle underlies \textit{robotic adaptation}, a hallmark of robotic intelligence.
\emph{Robots need to assess what changes in their surroundings mean for their current goals and determine which actions to preserve, revise, or abandon.}

Despite its importance, this ability remains underexplored in existing robotic benchmarks.
RoboCasa365 \citep{nasiriany2026robocasa365}, RoboTwin \citep{chen2025robotwin}, and RoboDojo \citep{chen2026robodojo} have substantially expanded the diversity of tasks and environments in which robots are evaluated.
More recent efforts examine mid-task instruction revisions \citep{jiang2026dynamic}, environmental disturbances \citep{zhang2026libero}, and real-time manipulation under evolving goals and environments \citep{team2026ruabench}.
Yet few benchmarks systematically examine how the consequences of environmental changes depend on the goal a robot is pursuing and how effectively it adapts to those consequences.

\begin{figure*}[t]
\centering
\includegraphics[width=\textwidth]{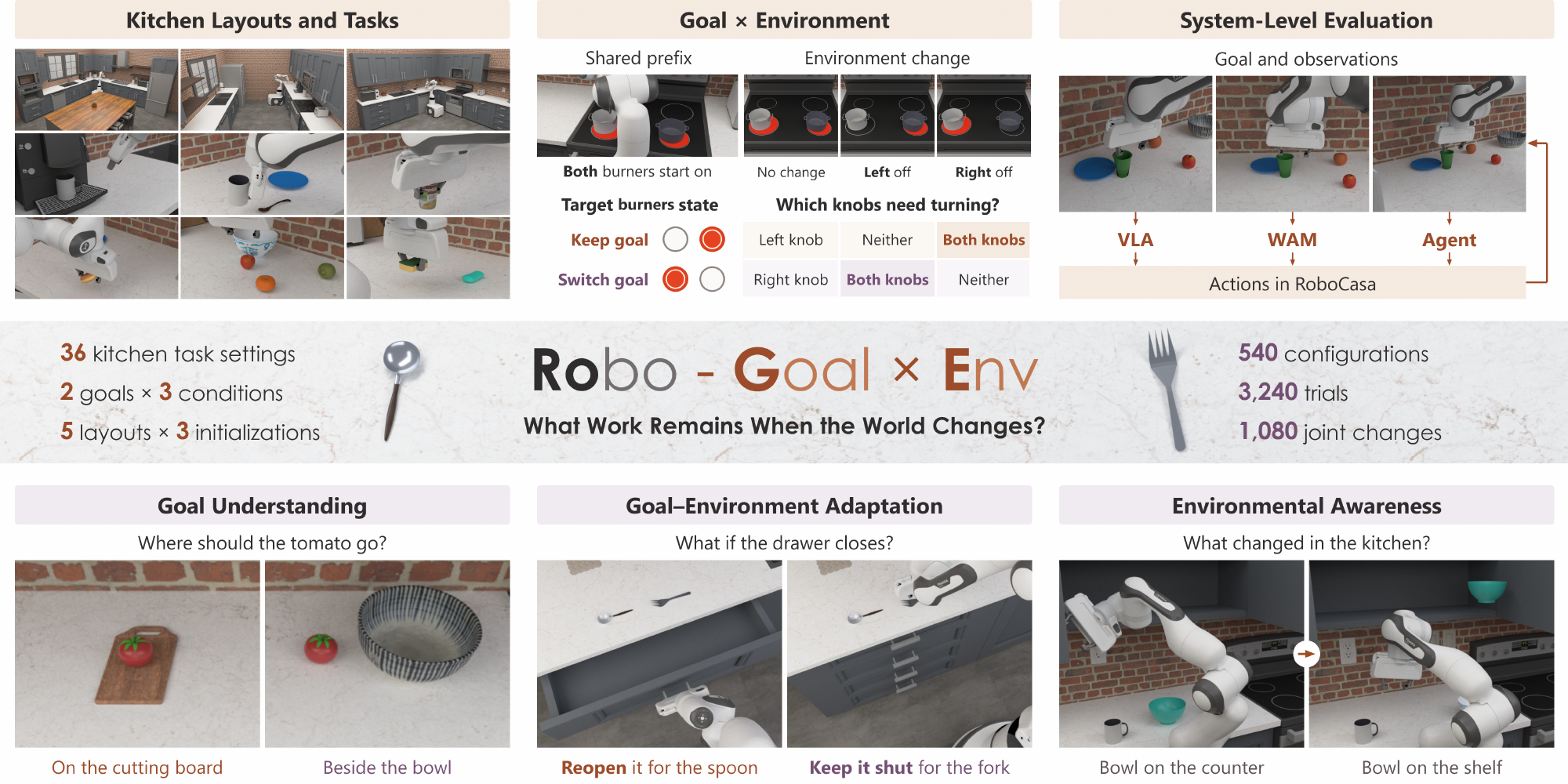}
\caption{\textbf{RoGE at a glance.} We cross two goals with three environmental conditions after a shared execution prefix. In the burner task, switching off the left burner can complete the original goal or leave both knobs to turn under the revised goal. The bottom row illustrates the three dimensions of adaptation.}
\label{fig:overview}
\end{figure*}

To bridge this gap, we introduce \textbf{RoGE}, a system-level benchmark for robotic adaptation (Figure~\ref{fig:overview}).
\emph{Our central idea is to vary what happens next while holding the robot's experience so far fixed.}
Each robot autonomously pursues its initial goal until it reaches a task-specific milestone.
Its observations and actions up to this point form a \textit{shared prefix} for six alternative continuations.

In our example, we branch once the robot opens the drawer.
The cook may keep the original request or ask the robot to set out the fork.
Under either goal, the scene stays undisturbed, the drawer slides shut, or the fork moves.
This lets us examine how the goal shapes the robot's response.

We evaluate robotic adaptation along three complementary dimensions.
For \textit{goal understanding}, we examine whether robots adjust their behavior to their current goals, whether retained or revised.
For \textit{environmental awareness}, we investigate whether robots respond appropriately to changes in their surroundings.
Finally, \textit{goal--environment adaptation} concerns whether robots can determine how an environmental change affects their current goal and adapt accordingly.

Evaluating this last dimension presents a particular challenge.
Suppose the fork moves across the counter.
A robot asked to stow the spoon can safely ignore the movement.
Even a robot asked to set out the fork might still succeed if the shifted fork remains within its original grasp.
\emph{Success alone therefore cannot reveal whether adaptation was necessary.}
To address this ambiguity, we introduce \textit{action~replay}.
For each goal, we replay the actions that succeeded in the undisturbed branch and examine whether they still work under changed conditions.

Controlled oracle experiments validate our evaluation framework and reveal distinct failure patterns at similar overall success rates.
Extensive evaluations show that frontier VLAs and WAMs handle environmental changes more reliably than goal revisions.
Their performance declines substantially when environmental changes invalidate previously successful actions.
More importantly, a goal revision can change whether an adjustment is necessary. 
A robot can complete the original task without responding to an environmental change and fulfill the revised request in an undisturbed scene. 
Neither test requires a response to that change. 
\emph{Even robots that handle both changes individually can fail when a revised goal makes a previously unnecessary adjustment essential.}
An agentic system \citep{gao2026hexashell} demonstrates promising adaptability, albeit with additional sensing capabilities and substantial inference costs.

\noindent\textbf{Our contributions are threefold.}
\textbf{First}, we formulate a system-level evaluation of robotic adaptation that captures how environmental changes affect ongoing tasks under different goals.
\textbf{Second}, we instantiate this evaluation protocol in RoboCasa365, constructing a comprehensive benchmark of 3,240 trials across six kitchen activities.
\textbf{Third}, we combine action replay, controlled oracle experiments, and extensive evaluations of robotic systems to reveal when adaptation is necessary and where current systems fall short.

\begin{figure*}[t]
\centering
\includegraphics[width=\textwidth]{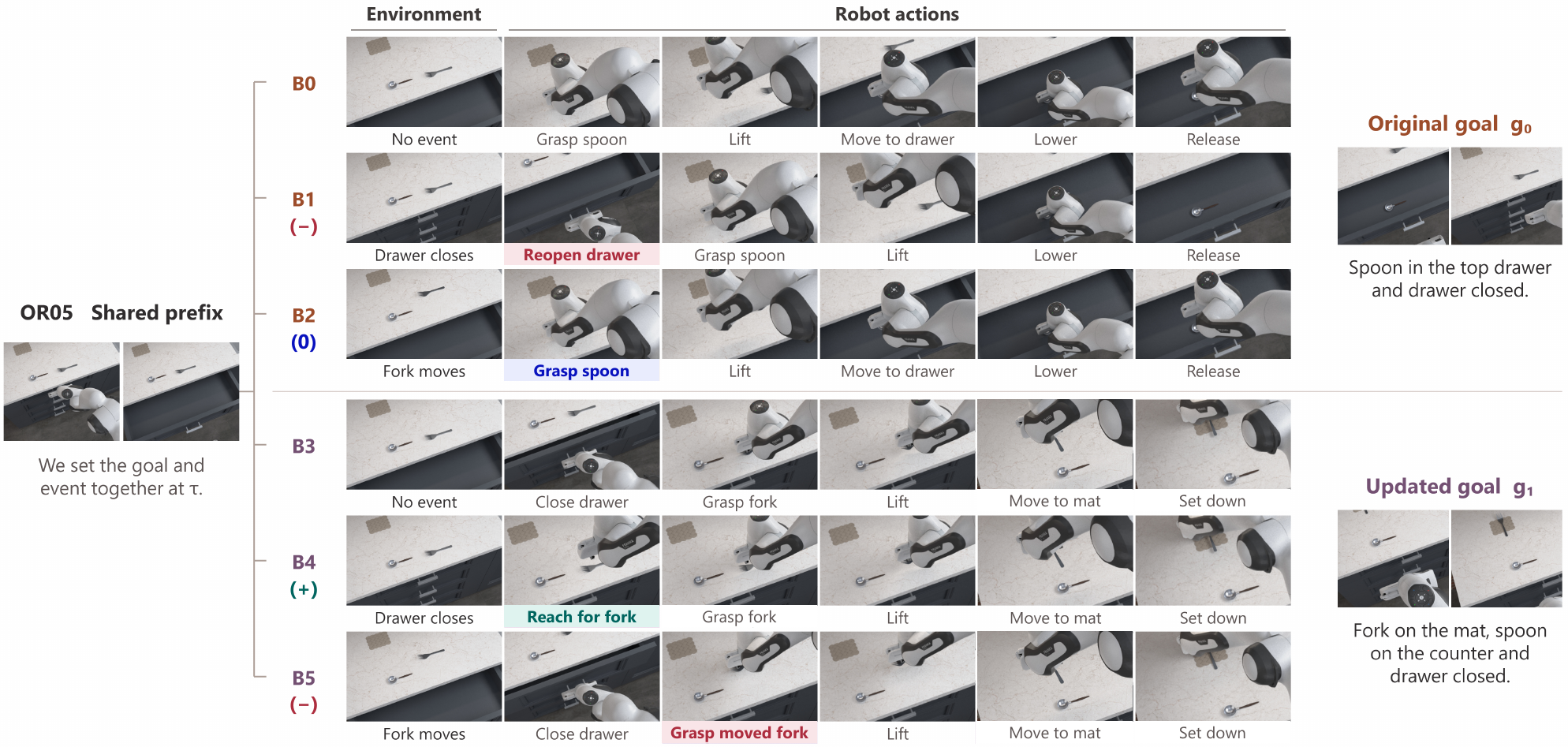}
\caption{\textbf{Shared-prefix evaluation and Goal $\times$ Environment design in \texttt{OR05}.}
At $\tau$, we vary the goal and the environment across six continuations.
Depending on the current goal, an environmental change can be disruptive $(-)$, irrelevant $(0)$, or facilitating $(+)$.
Highlighted actions illustrate the work remaining under each goal.}
\label{fig:contrasts}
\end{figure*}

\section{Related Work}
\label{sec:related}
% !TeX root = ../paper.tex
We examine how existing benchmarks vary goals and environments, with particular attention to what they hold fixed across trials.
This distinction matters because robots starting from identical scenes may have made substantially different progress by the time a change occurs.
Appendix~\ref{app:comparison} provides a detailed comparison of evaluation protocols.

\noindent\textbf{Generalization across tasks and environments.}
RoboCasa and RoboCasa365 \citep{nasiriany2024robocasa,nasiriany2026robocasa365} evaluate generalization across household tasks and kitchen layouts.
RoboTwin~2.0 \citep{chen2025robotwin} introduces extensive domain randomization, and RoboDojo \citep{chen2026robodojo} extends evaluation across simulated and physical environments.
Flint \citep{deng2026benchmarking} further examines how agents infer objectives through physical interaction across puzzle variants.
Particularly relevant to our work, ManipScope \citep{li2026manipscope} crosses target instructions with object layouts to distinguish instruction following from object and spatial preferences.
These comparisons reveal how robots respond to different initial conditions, leaving open how they adapt once execution is underway.

\noindent\textbf{Adaptation during execution.}
MOSAIC \citep{yang2026mosaic} introduces different instructions after a shared history to study memory, while DTU-Bench \citep{jiang2026dynamic} examines goal revisions at different stages of manipulation.
Recent studies reveal that robotic policies often continue pursuing earlier targets despite receiving new instructions \citep{hong2026derail}.
Interestingly, a policy that frequently recovers from dropping an object may still struggle to switch tasks following an instruction update \citep{elseiagy2026instruction}.

Environmental interventions provide a complementary perspective.
LIBERO-Pro2.0 \citep{zhou2026libero} evaluates robustness to runtime perturbations.
LIBERO-MAX \citep{zhang2026libero} and CALVIN-MAX \citep{pakdamansavoji2026calvin} isolate the effects of disturbances and their timing.
LIBERO-RECOVER \citep{liu2026libero} and RoboRecover \citep{li2026roborecover} further examine whether robots can recover from intermediate execution failures and complete their original tasks.
These studies primarily examine how robots recover while pursuing a \mbox{given objective}.

\noindent\textbf{Interplay between goals and environments.}
Recent benchmarks increasingly incorporate both evolving objectives and dynamic environments.
TARSphere-Bench \citep{xu2026tarsphere} evaluates disruptions and task updates under separate conditions.
MAGMA-Bench \citep{bernat2026magma} introduces mission updates and execution failures in multi-robot tasks, while RUABench \citep{team2026ruabench} includes changing orders alongside continuously moving objects.
ProAct-VLM \citep{ahmed2026proact} further explores proactive replanning in manipulation tasks involving both environmental changes and goal revisions.

Robots must decide which environmental changes require a response and which they can ignore \citep{peng2026ignore}.
Depending on the current goal, the same event can undo progress, complete part of the task, or leave the remaining work unchanged.
To isolate this effect, RoGE tests each goal from a shared prefix, with and without the event.

\section{The RoGE Benchmark}
\label{sec:benchmark}
% !TeX root = ../paper.tex
To examine how robots adapt to changing goals and environments, we construct alternative continuations of their own execution.
Appendix~\ref{app:benchmark} provides detailed task specifications and evaluation rules.
We revisit the drawer task (\texttt{OR05}) from Section~\ref{sec:intro}.
Imagine a spoon and a fork on the kitchen counter.
While setting the table, the cook asks the robot to put the spoon in the top drawer and close it.

\subsection{Shared-Prefix Evaluation}
\label{sec:prefix}

The robot opens the drawer, but it slides shut as soon as the robot releases the handle.
Suppose the robot then fails to stow the spoon.
Would it have succeeded had the drawer stayed open?
We could reset the kitchen and let the robot try again without the disturbance.
Yet on a second attempt, it might pull the drawer farther open, nudge the spoon, or release the handle at a different angle.
Any of these differences could affect the outcome.

To control for this variation, we let the robot pursue the original goal $g_0$ autonomously and branch once it reaches a task milestone and both environmental changes are feasible.
In this task, the drawer must be open, the spoon still on the counter, and the gripper clear of the handle.
If the robot uses a different action order that bypasses the milestone, we branch at task completion and flag these trials separately, provided both environmental changes remain feasible.
At the first eligible step $\tau$, all six branches inherit the same physical state and history of observations and actions.
Each continues from this shared prefix in isolation.

\subsection{Goal \texorpdfstring{$\times$}{x} Environment Design}
\label{sec:crossing}

From the shared prefix, we vary the robot's goal and its environment, both separately and together (Figure~\ref{fig:contrasts}).
In \texttt{OR05}, the cook may retain the original request ($g_0$) or ask the robot to leave the spoon on the counter, place the fork on the placemat, and close the drawer ($g_1$).
Under either goal, the scene may remain undisturbed ($e_0$), the drawer may slide shut ($e_1$), or the fork may move ($e_2$).
We match each change's timing and motion across goals.

\begin{table}[htbp]
\caption{\textbf{Goal $\times$ Environment in \texttt{OR05}.}
Signs indicate disruption \textcolor{geFail}{$\boldsymbol{(-)}$}, facilitation \textcolor{geFork}{$\boldsymbol{(+)}$}, or no effect \textcolor{blue!70!geInk}{$\boldsymbol{(0)}$} on the current goal.}
\label{tab:setting-grid}
\centering
\small
\begin{tabular}{lccc}
\toprule
Goal & No change & Drawer closes & Fork moves \\
 & $e_0$ & $e_1$ & $e_2$ \\
\midrule
$g_0$ Stow spoon & $B_0$ & $B_1$ \textcolor{geFail}{$\boldsymbol{(-)}$} & $B_2$ \textcolor{blue!70!geInk}{$\boldsymbol{(0)}$} \\
$g_1$ Set out fork & $B_3$ & $B_4$ \textcolor{geFork}{$\boldsymbol{(+)}$} & $B_5$ \textcolor{geFail}{$\boldsymbol{(-)}$} \\
\bottomrule
\end{tabular}
\end{table}

Since the requests may differ in difficulty, we give each goal its own undisturbed control ($B_0$ or $B_3$ in Table~\ref{tab:setting-grid}) to isolate the effect of each environmental change.

\emph{We design each setting around how an environmental change affects the work remaining under each goal.}
In \texttt{OR05}, both requests require a closed drawer.
If it slides shut before the spoon is inside, it hinders the original task but partly fulfills the revised request.
Across RoGE, we pair each everyday kitchen task with a plausible revision and two changes that could occur under either goal.

\subsection{Benchmark Composition and Coverage}
\label{sec:coverage}

Each \textit{setting} specifies two goals and their success criteria, a milestone, and two environmental changes.
Our 36 settings span the six kitchen activities in RoboCasa365 \citep{nasiriany2026robocasa365}, with two Easy, two Medium, and two Hard settings per activity.
We average the number of semantic operations across both undisturbed reference executions, including the shared prefix.
This average is below two for Easy, exactly two for Medium, and above two for Hard.

Each \textit{configuration} specifies a setting, kitchen layout, and initial object arrangement.
We adapt motion paths to each layout while preserving task dependencies.
Across 36 settings, five layouts with three initializations each yield 540 configurations and 3,240 trials per policy seed.

\subsection{Evaluation Protocol}
\label{sec:evaluation}

% Queue the double-column table for the opening page of Oracle Validation.
% !TeX root = ../paper.tex
% GE36-v08-oracle-validation/panels.csv. Compute each rate from branch outcomes before rounding.
\begin{table*}[t]
\caption{\textbf{Oracle performance across 540 configurations.}
All runs reach the branch point. Noise variants (gray) use three seeds per configuration, giving 1,620 runs each.
Base denotes the unchanged task. Overall weights all six branches equally.}
\label{tab:validation}
\centering
\small
\newcommand{\geNoiseCell}[1]{\textcolor{black!65}{\textit{#1}}}
\begin{tabular}{lrrrrrr}
\toprule
\multicolumn{2}{c}{Oracle and coverage} & \multicolumn{5}{c}{Success rate (\%)} \\
\cmidrule(lr){1-2}\cmidrule(lr){3-7}
Oracle & Reach & Base & Goal & Env & Joint & \textbf{Overall} \\
\midrule
Full oracle & 540 & 100 & 100 & 100 & 100 & \textbf{100} \\
\geNoiseCell{~+ noise (10~mm)} & \geNoiseCell{1,620} & \geNoiseCell{100} & \geNoiseCell{100} & \geNoiseCell{100} & \geNoiseCell{99.97} & \geNoiseCell{\textbf{99.99}} \\
\geNoiseCell{~+ noise (30~mm)} & \geNoiseCell{1,620} & \geNoiseCell{82.41} & \geNoiseCell{80.49} & \geNoiseCell{80.15} & \geNoiseCell{80.25} & \geNoiseCell{\textbf{80.62}} \\
\geNoiseCell{~+ noise (60~mm)} & \geNoiseCell{1,620} & \geNoiseCell{57.90} & \geNoiseCell{51.67} & \geNoiseCell{55.99} & \geNoiseCell{53.18} & \geNoiseCell{\textbf{54.65}} \\
Ignore goal updates & 540 & 100 & 0 & 100 & 0 & \textbf{50} \\
Ignore environmental changes & 540 & 100 & 100 & 43.06 & 31.94 & \textbf{58.33} \\
Selective replay & 540 & 100 & 100 & 100 & 31.94 & \textbf{77.31} \\
\bottomrule
\end{tabular}
\end{table*}

We evaluate each system end to end through its native observation and action interfaces.
We state goal revisions explicitly, while robots must infer environmental changes from observations.
We withhold branch identities, privileged simulator states, and reference actions.

Each robot must reach the branch point through its own actions.
We report \textit{Reach}, the number of runs that do so, and count a missed branch point as six failures.
Each continuation is evaluated by its final outcome under the active goal, regardless of the sequence of actions taken.

We rank systems by overall success rate (\SR), the percentage of successful branch trials across all evaluated configurations.
We also report success rates under four conditions to examine complementary aspects of robotic adaptation.
Relative to the unchanged task ($B_0$), goal revisions alone ($B_3$) probe goal understanding, while environmental changes alone ($B_1, B_2$) probe environmental awareness. 
Joint conditions ($B_4, B_5$) further probe goal--environment adaptation by testing whether robots can respond to environmental changes under revised goals.

Success under a changed condition, however, does not establish whether adaptation was necessary.
Suppose the robot successfully sets out the fork in both $B_3$ and $B_5$ of \texttt{OR05}.
If the fork moves only slightly in $B_5$, the robot might succeed because the grasp in $B_3$ remains effective in $B_5$.

To determine whether the previously successful actions remain sufficient, we return to the shared branch point and replay the actions from each successful undisturbed branch ($B_0$ or $B_3$) under both environmental changes without querying the policy.
A sequence is \textit{valid} if replay achieves the same goal and \textit{invalidated} otherwise.
This enables two complementary comparisons.

Holding the environmental change fixed, we compare the validity of the two recorded sequences whenever both undisturbed branches succeed.
This reveals how the consequences of an environmental change depend on the current goal.
Conversely, holding the goal and recorded sequence fixed, we identify cases in which one environmental change preserves the sequence while the other invalidates it.
We then compare autonomous success under these two conditions to assess how reliably robots adapt when previously successful actions no longer work.

\section{Oracle Validation}
\label{sec:validation}
% !TeX root = ../paper.tex
% v0.8 oracle panels. Isambard 9806324, 9864808, 9864809.
We use controlled oracles to test whether our design distinguishes capability deficits and whether joint testing reveals failures that separate tests miss.

\subsection{Distinguishing Capability Deficits}
\label{sec:validation-controls}
\label{sec:diagnosis}

We first manually check all six branches of one random configuration per setting.
We then test feasibility with the \textit{Full oracle}, which plans from the goal and simulator state.
With assisted grasping and fixture control, it completes all 3,240 branches in 540 configurations (Table~\ref{tab:validation}).

To simulate imprecise execution of a correct plan, we add Gaussian noise to the Full oracle's manipulation targets.
As the standard deviation increases from 10 to 60~mm, overall \SR{} falls from 99.99\% to 54.65\%, confirming that our evaluation is sensitive to the severity of execution errors.

We next examine whether the benchmark can distinguish execution errors from failures to respond to changes in goals or environments.
We remove the noise and disable one response at a time.
\textit{Ignore goal updates} adapts to the scene but continues pursuing the original goal (overall \SR{} of 50.00\%).
\textit{Ignore environmental changes} repeats the actions that succeeded for the current goal in the undisturbed scene (overall \SR{} of 58.33\%).
Both succeed without the ignored change.

\emph{Despite similar overall success rates, the two ablated oracles and the 60~mm oracle exhibit distinct failure patterns.}
Execution noise degrades performance across all four conditions, whereas ignoring goal updates leads to failure on every revised request.
Interestingly, Ignore environmental changes achieves a higher overall \SR{} than Ignore goal updates.
This advantage arises because the recorded actions still work in 37.50\% of trials pooled across the Environment only and Joint conditions.

\subsection{The Necessity of Joint Testing}
\label{sec:replay}

This raises a deeper question about whether some environmental changes have little consequence for either goal.
The aggregate success rate cannot distinguish such changes from those that preserve the recorded actions for one goal but invalidate them for the other.

To distinguish these possibilities, we revisit the action replays underlying the 37.50\% success rate.
In each of the 540 configurations, Ignore environmental changes replays the Full oracle's commands from $B_0$ in $B_1$ and $B_2$, and those from $B_3$ in $B_4$ and $B_5$.
These four replays per configuration yield 2,160 trials.
Pairing the two goals under each change gives 1{,}080 pairs (Table~\ref{tab:replay-effects}).
In no pair do both sequences remain valid.
Both fail in 270 pairs, and exactly one fails in the remaining 810 (75\%), spanning 31 of the 36 settings.
\emph{Every successful replay thus has a counterpart in which the same change invalidates the actions for the other goal.}

\begin{table}[htbp]
\caption{\textbf{Replay across goals.} We pair $B_1$ with $B_4$ and $B_2$ with $B_5$.
Bold counts mark pairs with exactly one valid sequence.}
\label{tab:replay-effects}
\centering
\small
\begin{tabular}{lcc}
\toprule
& \multicolumn{2}{c}{Actions from $B_3$} \\
\cmidrule(lr){2-3}
Actions from $B_0$ & Valid & Invalidated \\
\midrule
Valid & 0 & \textbf{465} \\
Invalidated & \textbf{345} & 270 \\
\bottomrule
\end{tabular}
\end{table}

% !TeX root = ../paper.tex
\definecolor{geVLAColor}{HTML}{5C99D1}
\definecolor{geWAMColor}{HTML}{DC7396}
\definecolor{geAgenticColor}{HTML}{A983DB}
\newcommand{\geVLA}{\textcolor{geVLAColor}{\ensuremath{\bullet}}}
\newcommand{\geWAM}{\textcolor{geWAMColor}{\ensuremath{\blacktriangle}}}
\newcommand{\geAgentic}{\textcolor{geAgenticColor}{\ensuremath{\blacksquare}}}

\begin{table*}[t]
\caption{\textbf{Autonomous performance on one fixed configuration per setting.}
\geVLA{} VLA, \geWAM{} WAM, \geAgentic{} agentic system.
Reach counts settings in which the system reaches the branch point (out of 36).
Base ($B_0$) and Goal ($B_3$, goal revision only) each cover 36 trials. Env ($B_1,B_2$, environmental change only) and Joint ($B_4,B_5$) each cover 72.
Overall weights all 216 branches equally, counting each missed branch point as six failures.
\textcolor{geFork}{Green} marks the two highest distinct results or shortest times per column, \textcolor{geSpoon}{orange} the two longest times.}
\label{tab:main-results}
\centering
\small
\newcommand{\geHigh}[1]{\cellcolor{geCool}\textcolor{geFork}{\textbf{#1}}}
\newcommand{\geSlow}[1]{\cellcolor{geWarm}\textcolor{geSpoon}{\textbf{#1}}}
\begin{tabularx}{\textwidth}{>{\raggedright\arraybackslash}Xrrrrrrrr}
\toprule
\multicolumn{2}{c}{System and coverage} & \multicolumn{5}{c}{Success rate (\%)} & \multicolumn{2}{c}{Mean time (s)} \\
\cmidrule(lr){1-2}\cmidrule(lr){3-7}\cmidrule(lr){8-9}
System & Reach & Base & Goal & Env & Joint & \textbf{Overall} & Total & Update \\
\midrule
\geAgentic{} HexaShell + GPT-6.3 Astra \citep{gao2026hexashell} & \geHigh{24} & \geHigh{36.11} & \geHigh{47.22} & \geHigh{37.50} & \geHigh{44.44} & \geHigh{41.20} & 109.61 & 6.63 \\
\geWAM{} Awomo-0.5I \citep{wam2026awomo} & \geHigh{24} & \geHigh{27.78} & 5.56 & \geHigh{25.00} & 6.94 & \geHigh{16.20} & 124.87 & 1.17 \\
\geVLA{} PRTS \citep{zhang2026prts} & 19 & 13.89 & \geHigh{8.33} & 18.06 & \geHigh{18.06} & \textbf{15.74} & \geHigh{71.02} & 0.92 \\
\geVLA{} Meituan-Robotics-0 \citep{team2026meituan} & 22 & 16.67 & \geHigh{8.33} & 23.61 & 8.33 & \textbf{14.81} & 102.56 & 0.96 \\
\geVLA{} REKI-2B \citep{marrie2026reki} & 23 & 19.44 & 5.56 & 22.22 & 8.33 & \textbf{14.35} & 76.82 & 0.82 \\
\geWAM{} HWM-0 \citep{wang2026hwm} & 23 & 19.44 & 5.56 & \geHigh{25.00} & 5.56 & \textbf{14.35} & 254.96 & 2.93 \\
\geVLA{} Xiaomi-Robotics-1 \citep{team2026xiaomi} & \geHigh{27} & 22.22 & \geHigh{8.33} & 19.44 & 5.56 & \textbf{13.43} & 89.04 & 0.70 \\
\geWAM{} WorldDreamer v5 \citep{wu2026world} & \geHigh{24} & 13.89 & \geHigh{8.33} & 19.44 & 6.94 & \textbf{12.50} & 136.11 & 1.45 \\
\geWAM{} PatchWAM \citep{wang2026action} & 22 & 19.44 & 2.78 & 20.83 & 4.17 & \textbf{12.04} & 98.70 & 0.66 \\
\geVLA{} MIRA \citep{dai2026mixed} & 17 & 11.11 & \geHigh{8.33} & 12.50 & 12.50 & \textbf{11.57} & 161.11 & \geSlow{12.19} \\
\geVLA{} RLDX-1 \citep{kim2026rldx} & 22 & 16.67 & 5.56 & 16.67 & 4.17 & \textbf{10.65} & 80.68 & \geHigh{0.32} \\
\geWAM{} Innata-0-WAM \citep{team2026innata} & 20 & 19.44 & 0.00 & 19.44 & 1.39 & \textbf{10.19} & \geSlow{784.36} & \geSlow{9.30} \\
\geWAM{} Motubrain 2.0 \citep{team2026motubrain} & \geHigh{24} & 19.44 & 2.78 & 11.11 & 5.56 & \textbf{9.26} & 91.48 & 3.05 \\
\geVLA{} GR00T N1.5 \citep{bjorck2025gr00t} & 21 & 13.89 & 5.56 & 11.11 & 4.17 & \textbf{8.33} & \geHigh{69.85} & 0.49 \\
\geWAM{} LoopWAM \citep{guo2026loopwam} & 23 & 19.44 & 0.00 & 11.11 & 4.17 & \textbf{8.33} & 100.21 & 2.00 \\
\geVLA{} $\pi$0.5 \citep{intelligence2025pi_} & 12 & 11.11 & 2.78 & 9.72 & 2.78 & \textbf{6.48} & 91.24 & \geHigh{0.13} \\
\geWAM{} ABot-M0.5 \citep{chen2026abot} & 17 & 8.33 & 5.56 & 5.56 & 1.39 & \textbf{4.63} & \geSlow{280.21} & 6.01 \\
\bottomrule
\end{tabularx}
\end{table*}

Crucially, what separate tests reveal depends on which goal's actions the change invalidates.
In 345 of the 810 pairs, the environmental change already invalidates the original goal's actions.
Testing the environmental change alone can therefore expose a failure to adapt.
In the remaining 465 pairs, however, the need for adjustment arises only under the revised goal.
A robot can pass both separate tests by following the original actions in the changed scene and the revised actions in the undisturbed scene.

To isolate this failure mode, we construct the \textit{Selective replay} oracle.
It follows the Full oracle on $B_0$--$B_3$ but repeats the undisturbed actions from $B_3$ in both joint branches.
Both oracles achieve 100\% success on the unchanged task and under either change alone. Under joint changes, however, Selective replay fails in all 465 cases above and in the 270 where neither sequence remains valid. Its success rate consequently falls to 31.94\% (345/1,080), while the Full oracle maintains 100\% success. Appendix~\ref{app:validation} further compares these failures with those caused by execution noise.

Joint testing exposes failures that separate tests miss, and action replay shows whether the robot needed to act differently.
\emph{Overall, even a robot that handles each change perfectly in isolation can fail to adapt to what an environmental change means for its current goal.}

\section{Experiments and Analysis}
\label{sec:experiments}
% !TeX root = ../paper.tex
% v0.8. Main audits 9880474, 9883032, 9883319. Replay 9882948, 9883630.
% Switch diagnostics 9883207, 9883698. Percentages are raw fractions.
We now turn to autonomous robotic systems, where even the opportunity to adapt depends on how far the robot progresses on its own.
We evaluate eight VLAs, eight WAMs, and one agentic system across all 36 settings.
To keep the evaluation tractable, we use a common configuration per setting (layout~3, initialization~1, policy seed~42).
As a sensitivity check, we repeat the oracle evaluation for each of the 15 layout--initialization combinations.
Every oracle's overall \SR{} stays within one percentage point of its full-grid result.
Appendix~\ref{app:experiments} provides further details on the evaluation conditions and supporting analyses.

\subsection{Overall Performance}
\label{sec:system-results}

\emph{Frontier VLAs and WAMs struggle to operate reliably as goals and environments change.}
Among the systems we evaluate, PRTS leads the VLAs with an overall \SR{} of 15.74\%, and Awomo-0.5I leads the WAMs with 16.20\% (Table~\ref{tab:main-results}).
No VLA or WAM completes all six branches of any setting.
HexaShell does so in eight settings and achieves an overall \SR{} of 41.20\%.
This result illustrates the potential of agentic systems for robotic adaptation, albeit at substantial inference cost.
HexaShell uses approximately 5M tokens across all 36 settings and takes an average of 6.63~s to make its first decision under a revised goal.

A missed branch point can create a gap in overall \SR{} before the robot encounters any change.
We therefore compare HexaShell with the leading VLA and WAM on the 17 settings in which all three reach the branch point (Table~\ref{tab:shared-coverage}).

\begin{table}[htbp]
\caption{\textbf{Performance under matched task coverage.}
Each system generates its own prefix in these 17 settings (10 Easy and 7 Medium).
Entries show successful trials over total trials.}
\label{tab:shared-coverage}
\centering
\small
\begin{tabular}{lcccc}
\toprule
System & Base & Goal & Env & Joint \\
\midrule
PRTS & 5/17 & 3/17 & 12/34 & 13/34 \\
Awomo-0.5I & 9/17 & 2/17 & 15/34 & 5/34 \\
HexaShell & 9/17 & 12/17 & 21/34 & 24/34 \\
\bottomrule
\end{tabular}
\end{table}

HexaShell and Awomo-0.5I each complete the unchanged task in nine settings, yet HexaShell fulfills the revised request far more often, with or without an environmental change.
PRTS completes fewer unchanged tasks than Awomo-0.5I but succeeds more than twice as often when both the goal and the environment change.
Even with task coverage constant, overall success rates can mask the underlying limitations of robotic systems in adapting to change.

\subsection{Adapting to a Single Change}
\label{sec:individual-joint}

To understand these limitations, we first establish what each robot can do without a change.
A failure after a change is difficult to interpret if the robot would also have failed without it.
We therefore focus on prefixes from which the robot completes the original task ($B_0$).
From each such prefix, we probe goal understanding by revising the request alone ($B_3$) and environmental awareness by changing the scene while keeping the goal fixed ($B_1,B_2$).
Both are system-level tests. Success depends on how the robot interprets the request and the scene, plans a response, and executes it.

\begin{figure}[!t]
\centering
\begingroup%
\definecolor{gcInk}{HTML}{393439}%
\definecolor{gcTick}{HTML}{716C73}%
\definecolor{gcBar}{HTML}{E7E4E3}%
\definecolor{gcGuide}{HTML}{E8E5E4}%
\definecolor{gcGoal}{HTML}{765074}%
\definecolor{gcEvent}{HTML}{C16232}%
\begin{tikzpicture}[x=1.35pt,y=8.55pt,line cap=round,line join=round,
  every node/.style={font=\sffamily\fontsize{6.80}{8.0}\selectfont,
    inner sep=0pt,outer sep=0pt,text=gcInk},
  tick/.style={font=\sffamily\fontsize{6.45}{7.4}\selectfont,text=gcTick},
  legend/.style={font=\sffamily\bfseries\fontsize{6.80}{8.0}\selectfont},
  key/.style={font=\sffamily\bfseries\fontsize{7.45}{8.5}\selectfont}]
  \path[use as bounding box] (-66.2,-.49) rectangle (106.9,19.05);
  \newcommand{\goalmark}[2]{\fill[gcGoal] (#1,#2) circle[radius=1.82pt];}
  \newcommand{\envmark}[2]{\fill[gcEvent] (#1,#2) circle[radius=1.82pt];}
  \goalmark{6.02}{18.54}
  \node[legend,anchor=west,text=gcGoal!85!black] at (10.27,18.54) {Goal revision};
  \envmark{52.72}{18.54}
  \node[legend,anchor=west,text=gcEvent!85!black] at (56.97,18.54) {Environmental event};
  \node[key,anchor=base east]
    at (-6.15,16.91) {System};
  \foreach \tick in {0,25,50,75,100}{
    \draw[draw=gcGuide,line width=.27pt] (\tick,-.42) -- (\tick,16.46);
    \node[anchor=base,tick] at (\tick,16.91) {\tick\%};
  }
  \foreach \modelname/\prefixes/\revised/\events/\row in {
    {HexaShell + GPT-6.3 Astra}/13/9/21/16,
    {Awomo-0.5I}/10/2/15/15,
    {PRTS}/5/1/9/14,
    {Meituan-Robotics-0}/6/1/9/13,
    {REKI-2B}/7/0/12/12,
    {HWM-0}/7/1/12/11,
    {Xiaomi-Robotics-1}/8/1/13/10,
    {WorldDreamer v5}/5/0/9/9,
    {PatchWAM}/7/1/12/8,
    {MIRA}/4/2/5/7,
    {RLDX-1}/6/1/11/6,
    {Innata-0-WAM}/7/0/12/5,
    {Motubrain 2.0}/7/0/5/4,
    {GR00T N1.5}/5/0/8/3,
    {LoopWAM}/7/0/6/2,
    {$\pi$0.5}/4/0/6/1,
    {ABot-M0.5}/3/0/2/0}{
    \node[anchor=base east,yshift=-2.34pt] at (-6.15,\row) {\modelname};
    \pgfmathsetmacro{\grate}{100*\revised/\prefixes}
    \pgfmathsetmacro{\erate}{100*\events/(2*\prefixes)}
    \draw[draw=gcBar,line cap=butt,line width=3.35pt] (\grate,\row) -- (\erate,\row);
    \goalmark{\grate}{\row}
    \envmark{\erate}{\row}
  }
\end{tikzpicture}%
\endgroup
\caption{\textbf{Success after a single change, by system.}
We use only prefixes where $B_0$ succeeds (3--13 per system).
Purple dots show success rates for goal revisions ($B_3$, one trial per prefix) and orange dots for environmental events ($B_1,B_2$, two trials per prefix).
Gray bars show the gap.}
\label{fig:individual-changes}
\end{figure}
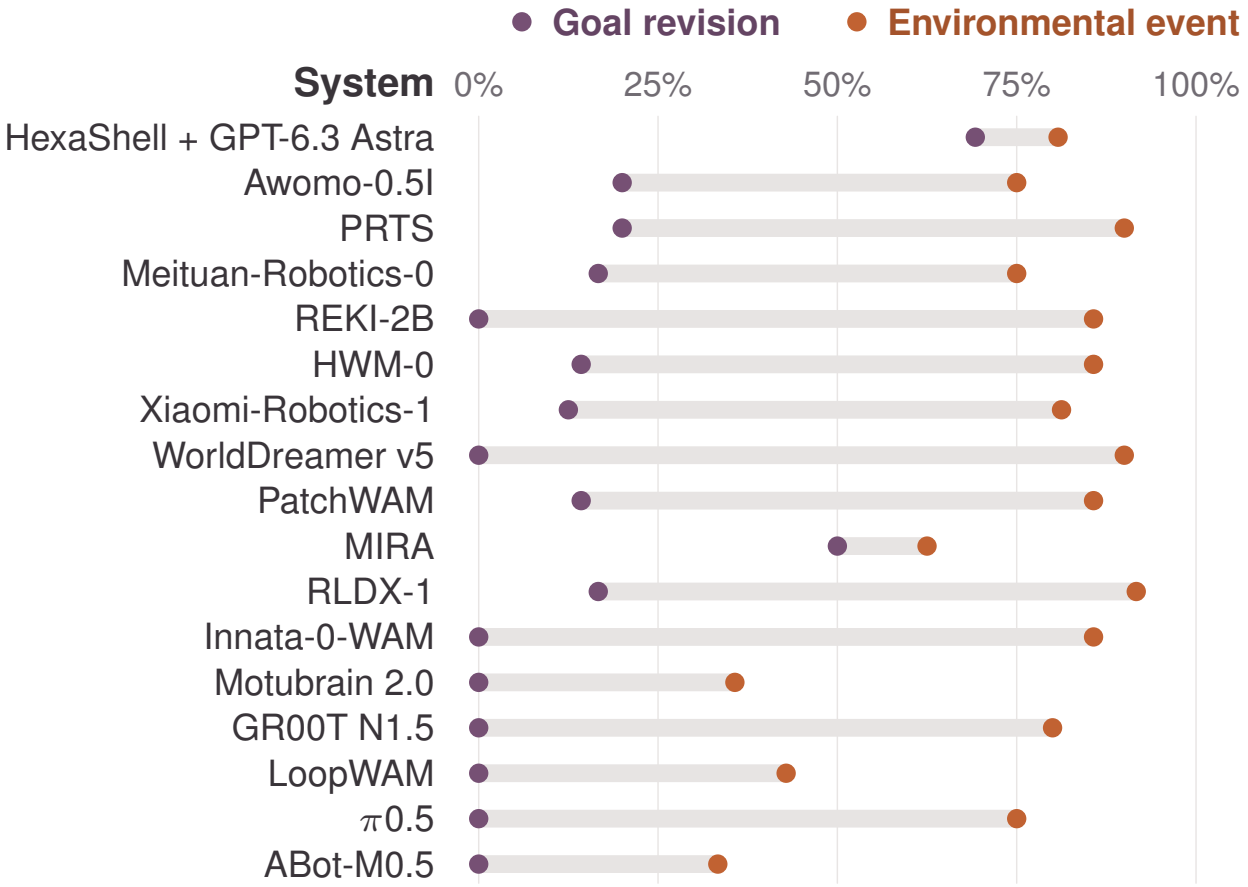

Figure~\ref{fig:individual-changes} reveals a consistent pattern across all 17 systems.
\emph{Success on the original task carries over more readily to environmental changes than to goal revisions.}
The gap exceeds 50 percentage points for 12 of the 16 VLAs and WAMs.
PRTS and Awomo-0.5I, the leading VLA and WAM by overall \SR, succeed in 90\% and 75\% of trials with an environmental change, respectively.
After a goal revision, both succeed in only 20\% of trials.
HexaShell shows the smallest gap, with success rates of 80.8\% after environmental changes and 69.2\% after goal revisions.

% !TeX root = ../paper.tex
% v0.8 / 03_goals_events.csv. Table 4 order.
% System / successful B0 prefixes / B3 successes / B1+B2 successes / row.

As shown in Section~\ref{sec:validation-controls}, the Ignore environmental changes oracle sometimes succeeds simply by repeating its original actions.
The gap in Figure~\ref{fig:individual-changes} may therefore reflect how often each type of change requires the robot to act differently.

To examine this possibility, we focus on eight settings where the user can ask the robot to place the same object at either of two destinations (\texttt{FP02}, \texttt{CK02}, \texttt{BV02}, \texttt{SV02}, \texttt{CL01}, \texttt{CL02}, \texttt{OR01}, \texttt{OR02}).
Consider \texttt{SV02}, where the robot has just picked up a bagel.
Without intervention ($B_0$), it places the bagel on the plate.
In \textit{tracking} ($B_2$), the plate moves, but the user still wants the bagel on it.
If the shift is small, releasing the bagel at the original location may still work.
We therefore replay the $B_0$ actions unchanged in $B_2$ to see whether the robot needs to adjust.
In \textit{switching} ($B_3$), the plate stays put, but the user asks for the bagel on the placemat instead.
Repeating the original actions would leave the bagel on the wrong surface.

Across the eight settings, the 16 VLAs and WAMs complete $B_0$ on 51 prefixes.
Only one replay succeeds when the original destination moves ($B_1$ or $B_2$).
Replay thus identifies 50 prefixes where both changes require an adjustment.
For each, we compare tracking and switching outcomes from the original autonomous trials (Table~\ref{tab:tracking-switching}).

\begin{table}[htbp]
\caption{\textbf{Tracking and switching from a shared prefix.}
Each of the 50 prefixes contributes one pair of autonomous VLA or WAM trials. Bold counts mark pairs with different outcomes.}
\label{tab:tracking-switching}
\centering
\small
\begin{tabular}{lccc}
\toprule
& \multicolumn{2}{c}{Switching} & \\
\cmidrule(lr){2-3}
Tracking & Success & Failure & Total \\
\midrule
Success & 6 & \textbf{28} & 34 \\
Failure & \textbf{1} & 15 & 16 \\
\midrule
Total & 7 & 43 & 50 \\
\bottomrule
\end{tabular}
\end{table}

VLAs and WAMs succeed in 68\% of tracking trials and only 14\% of switching trials.
On 28 prefixes spanning 13 of the 16 models, the robot tracks the moving destination but fails to switch to the alternative.
Only one prefix exhibits the reverse pattern.
HexaShell succeeds at both tracking and switching on all five of its qualifying prefixes.

Differences in placement geometry may contribute to the gap for VLAs and WAMs, although the initial distance from the object to the destination alone cannot explain it (Appendix~\ref{app:matched-systems}).
These results suggest that \emph{even when both changes require the robot to redirect the same object, these VLAs and WAMs are better at adjusting where to act than at reconsidering which goal to pursue.}

\subsection{Goal--Environment Adaptation}
\label{sec:selective-adaptation}

These two abilities are closely intertwined.
The same environmental change can have very different consequences once the goal is revised.
In \texttt{SV02}, the robot can typically ignore a shift of the placemat when placing the bagel on the plate.
Once the user asks for the bagel on the placemat instead, the placemat's new position determines where the robot should release the bagel.
This illustrates two key aspects of goal--environment adaptation.
The challenge posed by an environmental change depends in part on whether it invalidates previously successful actions.
Whether they remain effective, in turn, depends on the current goal.

We first examine how task success varies with the need to adapt.
We hold the goal fixed and replay the same successful action sequence under each of the two environmental changes.
For 122 of the 158 successful undisturbed trajectories, replay succeeds under one change and fails under the other.
Replay tells us which event requires an adjustment.
To assess how well the robot adjusts, we compare its autonomous performance under the two events (Table~\ref{tab:recovery-preservation}).
Across the 103 qualifying VLA and WAM trajectories, success falls from 73.8\% when the recorded actions still work to 57.3\% when they fail.
This decline occurs in 11 of the 16 VLAs and WAMs.
HexaShell succeeds in 18 of its 19 qualifying trials under each condition.
\emph{VLAs and WAMs are considerably less reliable when an environmental change requires them to act differently.}

\begin{table}[htbp]
\caption{\textbf{Autonomous success by replay outcome.}
Each trajectory contributes one trial per column.
Replay determines the column. The robot's autonomous execution determines success.}
\label{tab:recovery-preservation}
\centering
\small
\begin{tabular}{lcc}
\toprule
 & \multicolumn{2}{c}{Recorded actions} \\
\cmidrule(lr){2-3}
System & Still valid & Invalidated \\
\midrule
VLAs & 41/51 & 32/51 \\
WAMs & 35/52 & 27/52 \\
HexaShell & 18/19 & 18/19 \\
\bottomrule
\end{tabular}
\end{table}

We next examine how the current goal shapes the need to adapt.
A revised goal can require a response to a change that the robot could previously ignore.
We therefore hold the environmental change fixed and compare the two goals.
On 19 prefixes, the robot fulfills both requests in separate undisturbed trials.
For each event, we replay the actions that succeeded under each goal.
The two events per prefix yield 38 comparisons.
In 30 of the 38 comparisons (78.9\%), the event invalidates the recorded actions for exactly one goal.
\emph{The goal dependence seen in the oracle experiments (Section~\ref{sec:replay}) thus extends to the robots' own actions.}

Building on these two findings, we further examine whether robots can adapt when a goal revision requires them to respond to an environmental change they could previously ignore.
We retain the 33 comparisons in which the robot succeeds on the original task, the goal revision alone, and the environmental change alone.
When both changes occur together, VLAs and WAMs succeed in only five of 17 trials, while HexaShell succeeds in all 16 of its trials (Table~\ref{tab:joint-success}).
The qualifying tasks differ across systems (Appendix~\ref{app:replay-systems}).

\begin{table}[htbp]
\caption{\textbf{Joint success after passing all three control branches.}
The bold column highlights changes that invalidate only the actions recorded for the revised goal.
Entries report autonomous successes over qualifying joint trials.}
\label{tab:joint-success}
\centering
\small
\begin{tabular}{lccc}
\toprule
& \multicolumn{3}{c}{Goals for which replay fails} \\
\cmidrule(lr){2-4}
System & Original only & \textbf{Revised only} & Both \\
\midrule
VLAs & 3/4 & \textbf{1/5} & 0/1 \\
WAMs & 0/2 & \textbf{1/4} & 0/1 \\
HexaShell & 6/6 & \textbf{7/7} & 3/3 \\
\bottomrule
\end{tabular}
\end{table}

Of particular interest are the nine VLA and WAM trials in which the environmental change leaves the original actions effective but invalidates those for the revised goal.
In the environment-only trial, the robot can ignore the change and still complete the original task.
In the goal-only trial, the robot fulfills the revised request in an undisturbed scene.
Neither individual test requires the robot to respond to the environmental change.
Only when both changes coincide must the robot adjust its actions to fulfill the revised goal.
VLAs and WAMs succeed in only two of these nine joint trials, while HexaShell succeeds in all seven of its qualifying trials.
\emph{Even robots that successfully handle both changes individually can fail when a goal revision makes a previously unnecessary adjustment essential.}

These findings highlight the value of integrating instruction following with environmental awareness.
The current goal should guide what the robot attends to, and its observations should guide how it acts.
We therefore argue that a hallmark of robotic intelligence is knowing which actions to preserve, revise, or abandon as goals and environments evolve.

\section{Conclusion}
\label{sec:conclusion}
% !TeX root = ../paper.tex
We introduced RoGE to evaluate how robotic systems adapt as goals and environments change.
It combines a shared-prefix Goal $\times$ Environment design with action replay to identify when robots need to act differently.
Our experiments reveal that frontier VLAs and WAMs struggle more with goal revisions than with environmental changes.
Their performance also declines substantially when environmental changes invalidate previously successful actions.
Crucially, a goal revision can turn an environmental change that a robot could safely ignore into one that demands a different response.
Testing each change separately can therefore miss such failures.
The agentic system we evaluated shows considerable promise in addressing this challenge, albeit at substantial inference cost.

Our autonomous tests cover one simulated configuration per setting. Limited progress on harder tasks restricts our analysis of adaptation.
Future work could explore more configurations, repeated changes within a task, and real-world settings.
We hope RoGE helps researchers build robots that adapt reliably as everyday tasks evolve.


% Authors are kindly asked to make their submissions as accessible as possible
% for everyone including people with disabilities and sensory or neurological
% differences. Tips of how to achieve this and what to pay attention to will be
% provided on the conference website \url{http://icml.cc/}.

% \section*{Software and Data}

% If a paper is accepted, we strongly encourage the publication of software and
% data with the camera-ready version of the paper whenever appropriate. This can
% be done by including a URL in the camera-ready copy. However, \textbf{do not}
% include URLs that reveal your institution or identity in your submission for
% review. Instead, provide an anonymous URL or upload the material as
% ``Supplementary Material'' into the OpenReview reviewing system. Note that
% reviewers are not required to look at this material when writing their review.

\newpage
% % Acknowledgements should only appear in the accepted version.
\section*{Acknowledgements}
The authors acknowledge the use of resources provided by the Isambard-AI~\cite{mcintosh2024isambard} National AI Research Resource (AIRR), operated by the University of Bristol and funded by the UK Government's Department for Business, Innovation, Science and Trade (DBIST) via UK Research and Innovation; and the Science and Technology Facilities Council [ST/AIRR/I-A-I/1023].
% \textbf{Do not} include acknowledgements in the initial version of the paper

% If a paper is accepted, the final camera-ready version can (and usually should)
% include acknowledgements.  Such acknowledgements should be placed at the end of
% the section, in an unnumbered section that does not count towards the paper
% page limit. Typically, this will include thanks to reviewers who gave useful
% comments, to colleagues who contributed to the ideas, and to funding agencies
% and corporate sponsors that provided financial support.

\section*{AI Disclosure Statement}
We used OpenAI Codex to assist in the design and implementation of RoGE, conducting experiments and analyses, creating figures, as well as polishing the manuscript.
The authors take full responsibility for this work.

% Authors are \textbf{required} to include an AI Disclosure Statement describing
% any substantive use of generative AI tools, such as large language models
% (LLMs), in the research and in the preparation of the paper. Routine editorial
% assistance (spelling, grammar, formatting) does not need to be disclosed. The
% statement should be in an unnumbered section next to the Acknowledgements and
% the Impact Statement, before the References, and does not count toward the
% page limit. It should be short, typically a few sentences.
% Authors remain fully responsible for the entire content of the paper,
% including any text, code, proofs or figures produced with the help of AI
% tools, and LLMs cannot be listed as authors. Disclosing the use of AI tools
% will not by itself count against a submission.

\section*{Impact Statement}
This paper presents work whose goal is to advance the field of machine learning. 
There are many potential societal consequences of our work, none of which we feel must be specifically highlighted here.

% Authors are \textbf{required} to include a statement of the potential broader
% impact of their work, including its ethical aspects and future societal
% consequences. This statement should be in an unnumbered section at the end of
% the paper (co-located with Acknowledgements and the AI Disclosure Statement -- they
% may appear in any order, but all must be before References), and does not count
% toward the paper page limit. It is not required for position papers. In many cases, where the ethical impacts and expected societal
% implications are those that are well established when advancing the field of
% Machine Learning, substantial discussion is not required, and a simple
% statement such as the following will suffice:

% ``This paper presents work whose goal is to advance the field of machine
% learning. There are many potential societal consequences of our work, none of
% which we feel must be specifically highlighted here.''

% The above statement can be used verbatim in such cases, but we encourage
% authors to think about whether there is content which does warrant further
% discussion, as this statement will be apparent if the paper is later flagged
% for ethics review.


\bibliography{reference}
\bibliographystyle{icml2027}

%%%%%%%%%%%%%%%%%%%%%%%%%%%%%%%%%%%%%%%%%%%%%%%%%%%%%%%%%%%%%%%%%%%%%%%%%%%%%%%
%%%%%%%%%%%%%%%%%%%%%%%%%%%%%%%%%%%%%%%%%%%%%%%%%%%%%%%%%%%%%%%%%%%%%%%%%%%%%%%
% APPENDIX
%%%%%%%%%%%%%%%%%%%%%%%%%%%%%%%%%%%%%%%%%%%%%%%%%%%%%%%%%%%%%%%%%%%%%%%%%%%%%%%
%%%%%%%%%%%%%%%%%%%%%%%%%%%%%%%%%%%%%%%%%%%%%%%%%%%%%%%%%%%%%%%%%%%%%%%%%%%%%%%
\newpage
\appendix
\onecolumn

\section{Comparison with Existing Benchmarks}
\label{app:comparison}
% !TeX root = ../paper.tex
Table~\ref{tab:comparison} compares how benchmarks vary goals and environments and which behaviors they assess.
For goal understanding, we distinguish changes in how a request is phrased from revisions that change what counts as success.
For environmental awareness, we distinguish variation in the initial scene from events that can alter the robot's progress during execution.

For goal--environment adaptation, the key distinction is what the protocol holds fixed when trials diverge.
In LIBERO-Goal-Switch, the policy reaches the switching state through its own actions, whereas CALVIN-Custom-Switch starts from a saved state along a scripted trajectory \citep{hong2026derail}.

In RoGE, the robot generates the prefix once, so differences in how it reaches the milestone cannot explain differences across branches.
We then cross goals and environmental changes. An undisturbed control for each goal lets us test whether a revision changes the need to respond to the same event.

\begin{table}[htbp]
\caption{\textbf{Comparison of evaluation protocols.}}
\label{tab:comparison}
\centering
\small
\begin{tabular}{lccc}
\toprule
Benchmark & Goal or instruction & Scene or execution context & Evaluation focus \\
\midrule
RoboCasa365 \citep{nasiriany2026robocasa365} & Diverse tasks & Kitchen configurations & Task generalization \\
RoboTwin~2.0 \citep{chen2025robotwin} & Diverse instructions & Domain randomization & Robust generalization \\
RoboDojo \citep{chen2026robodojo} & Diverse tasks & Simulation and reality & Sim-to-real performance \\
Flint \citep{deng2026benchmarking} & Inferred objectives & Puzzle variants & Cross-episode consistency \\
RoboInF \citep{guo2026roboinf} & Instruction variants & Matched initial states & Instruction fidelity \\
RoboColiseum \citep{yin2026robocoliseum} & Target descriptions & View and initial pose & Manipulation robustness \\
ManipScope \citep{li2026manipscope} & Target selection & Object layouts & Instruction following at reset \\
MOSAIC \citep{yang2026mosaic} & Delayed requests & Shared prior experience & Memory-dependent execution \\
DTU-Bench \citep{jiang2026dynamic} & Mid-task revisions & Different execution stages & Revision timing \\
LIBERO-Goal-Switch & Mid-task revisions & Policy-generated states & Online task switching \\
CALVIN-Custom-Switch & Revised requests & Saved intermediate states & Post-switch adaptation \\
LIBERO-Dynamic \citep{ren2026libero} & Fixed request & Moving targets & Dynamic manipulation \\
LIBERO-Belt \citep{kim2026libero} & Fixed request & Conveyor motion & Motion and latency \\
LIBERO-Pro2.0 \citep{zhou2026libero} & Rephrased requests & Runtime perturbations & Perturbation robustness \\
LIBERO-MAX \citep{zhang2026libero} & Fixed request & Mid-task disturbances & Response to disturbances \\
LIBERO-Recover \citep{liu2026libero} & Fixed request & Recorded failure states & Failure recovery \\
RoboRecover \citep{li2026roborecover} & Fixed request & Replayed action prefixes & Recovery from deviations \\
CALVIN-MAX \citep{pakdamansavoji2026calvin} & Instruction revisions & Separate disturbances & Sensitivity to event timing \\
TARSphere-Bench \citep{xu2026tarsphere} & Task updates & Environmental disruptions & Response to separate changes \\
MAGMA-Bench \citep{bernat2026magma} & Mission updates & Execution failures & Dynamic multi-robot planning \\
RUABench \citep{team2026ruabench} & Order updates & Moving objects & Real-time adaptation \\
\midrule
RoGE (ours) & Mid-task revisions & Matched events and controls & Goal--environment adaptation \\
\bottomrule
\end{tabular}
\end{table}

\section{Additional Benchmark Details}
\label{app:benchmark}
% !TeX root = ../paper.tex
Table~\ref{tab:settings} summarizes the requests, milestones, and environmental changes for all 36 settings.
We use a Franka Panda arm on a mobile base in five kitchen layouts.
Three initial object arrangements per layout yield 540 configurations with the same goals and success criteria for each setting.

\noindent\textbf{Task difficulty.}
Each object transfer, fixture operation, or control adjustment counts as one semantic operation.
A transfer includes grasping, moving, and releasing the object.
We count operations from reset in both undisturbed reference executions ($n_0$ for $g_0$, $n_1$ for $g_1$), including work that the revision later makes unnecessary.
In \texttt{OR05}, opening the drawer, placing the utensil, and closing the drawer give $n_0=n_1=3$.
The mean of the two counts is below two for Easy, exactly two for Medium, and above two for Hard.

\noindent\textbf{Branching.}
The robot has 1,800 steps at 20~Hz to reach the branch point.
We branch as soon as the robot reaches the milestone and both changes are feasible.
If the robot bypasses the milestone, it can still branch once $g_0$ has held for ten frames, the gripper is clear, and both changes are feasible.
We record whether $g_0$ was complete at the branch point.

We compute each change's path at the branch point, accounting for obstacles and workspace boundaries.
Its timing and motion match across goals.
We verify that all branches share the same physical state and history of observations and actions.
Environmental changes are unannounced.
A revised request replaces the original immediately, but the robot finishes any queued actions before its next decision.

\noindent\textbf{Scoring.}
Each continuation lasts up to 900 steps.
A system may issue \texttt{STOP} once, after which the robot holds still.
We select a single ten-frame window independently of task success.
All ten frames must follow the branch point and the confirmed completion of any scheduled change.
We use the first eligible window ending at or after \texttt{STOP}.
If the system never issues \texttt{STOP}, we score the final ten frames.

All conditions of the active goal must hold throughout the window.
Some tasks permit holding an unrelated object.
When two landmarks are plausible destinations, the object must satisfy the requested relation and be closer to the assigned landmark in the horizontal plane.
When the destinations are alternative supports, the object must rest on the requested support without also resting on the other.

Missing the branch point counts as six failures.
If trajectory review confirms that the robot obstructed a scheduled change, we allow one rerun of all six branches under the same configuration, seed, and budget.
The rerun replaces all six outcomes. If the obstruction recurs, only the affected branches fail on that basis.

\noindent\textbf{Reading the task table.}
For each change, the two symbols describe its effect on $g_0$ and $g_1$, respectively.
A change can disrupt progress ($-$), leave the required work unchanged ($0$), or complete part of it ($+$).
We use $?$ when the effect depends on scene geometry and $q$ when a coworker's contribution changes the quantity the robot must supply.
The annotations are hidden from the robot and do not affect scoring.

\newcommand{\GEactivity}[3]{%
  \multicolumn{2}{c}{\textbf{#1} (\texttt{#2}--\texttt{#3})}\\*
  \toprule
  \endfirsthead
  \multicolumn{2}{c}{\textbf{#1} (\texttt{#2}--\texttt{#3})}\\*
  \toprule
  \endhead
}
\newcommand{\GEsetting}[8]{%
  \textbf{\texttt{#1}} & \textbf{#2} (#3) \\*
  Original goal & #4 \\*
  Revised goal & #5 \\*
  Milestone & #6 \\*
  Change $e_1$ & #7 \\*
  Change $e_2$ & #8 \\
}

\begingroup
\small
\begin{longtable}{lp{.85\linewidth}}
\caption{\textbf{RoGE settings by activity.}}
\label{tab:settings}\\
\GEactivity{Food Preparation}{FP01}{FP06}
\GEsetting{FP01}{Baking supplies}{Easy, $n_0=1$, $n_1=2$}
  {Take the milk from the counter and put it beside the mixing bowl.}
  {Return the milk to its spot on the counter. Put the egg beside the mixing bowl.}
  {The robot grasps and lifts the milk clear of the mixing bowl.}
  {$(-,-)$ The mixing bowl slides across the counter.}
  {$(0,-)$ The egg shifts position.}
\midrule
\GEsetting{FP02}{Tomato for chopping}{Easy, $n_0=1$, $n_1=1$}
  {Put the tomato on the cutting board.}
  {Put the tomato on the counter beside the mixing bowl, off the cutting board.}
  {The robot grasps and lifts the tomato.}
  {$(-,?)$ The cutting board shifts on the counter.}
  {$(0,-)$ The mixing bowl shifts on the counter.}
\midrule
\GEsetting{FP03}{Fruit lunchbox}{Medium, $n_0=2$, $n_1=2$}
  {Open the fridge and put the apple in the lunchbox.}
  {Keep the apple in the fridge. Put the orange from the fridge in the lunchbox.}
  {The fridge is open, both fruits are inside, the lunchbox is empty and the gripper is clear.}
  {$(-,-)$ The empty lunchbox slides sideways on the counter.}
  {$(0,-)$ The orange shifts position.}
\midrule
\GEsetting{FP04}{Sandwich prep}{Medium, $n_0=2$, $n_1=2$}
  {Open the fridge and move the bowl of fillings to the sandwich prep area.}
  {Keep the fillings in the fridge. Leave exactly one bread slice on the prep tray and the rest on the counter.}
  {The fridge is open, the bowl is inside, the bread is off the tray and the gripper is clear.}
  {$(0,q)$ A coworker puts a slice of bread on the prep tray.}
  {$(-,0)$ The bowl of fillings shifts position.}
\midrule
\GEsetting{FP05}{Vegetable board}{Hard, $n_0=3$, $n_1=3$}
  {Place both vegetables on the vegetable board. Leave the loose item off the board.}
  {Leave both vegetables on the counter. Put the loose item on the vegetable board and the bread on the other board.}
  {The loose item rests off the board, both vegetables are off the board and the gripper is empty.}
  {$(-,+)$ The loose item slides back onto the vegetable board.}
  {$(0,-)$ The bread shifts position.}
\midrule
\GEsetting{FP06}{Split a fruit order}{Hard, $n_0=3$, $n_1=4$}
  {Put the apple and orange beside the bowl and the lime beside the plate.}
  {Put the apple and orange beside the plate and the lime beside the bowl.}
  {The robot has released the apple beside the bowl.}
  {$(-,-)$ The bowl shifts on the counter.}
  {$(-,-)$ The plate shifts on the counter.}
\bottomrule
\end{longtable}

% Give each continuation a distinct PDF anchor without advancing the table number.
\newcounter{GEcontinuation}
\renewcommand{\LTcaptype}{GEcontinuation}
\begin{longtable}{lp{.85\linewidth}}
\GEactivity{Cooking}{CK01}{CK06}
\GEsetting{CK01}{Finish one burner}{Easy, $n_0=1$, $n_1=1$}
  {Turn off the left of the two front burners and keep the right one on.}
  {Keep the left front burner on and turn off the right one.}
  {The robot reaches for the left front knob with an empty gripper or begins turning off either front burner.}
  {$(+,-)$ The left front burner turns off.}
  {$(-,+)$ The right front burner turns off.}
\midrule
\GEsetting{CK02}{Cover the saucepan}{Easy, $n_0=1$, $n_1=1$}
  {Put the lid on the saucepan.}
  {Leave the saucepan open and set the lid on the placemat.}
  {The robot grasps and lifts the saucepan lid.}
  {$(?,-)$ The placemat shifts on the counter.}
  {$(-,?)$ The saucepan shifts on the counter.}
\midrule
\GEsetting{CK03}{Seasoning for the simmer}{Medium, $n_0=2$, $n_1=2$}
  {Turn off the left front burner and put the paprika beside the bowl.}
  {Keep the left front burner on. Move the paprika to the plate side and the salt beside the bowl.}
  {The robot grasps and lifts the paprika or begins turning off the left front burner.}
  {$(-,-)$ The bowl shifts on the counter.}
  {$(+,-)$ The left front burner turns off.}
\midrule
\GEsetting{CK04}{Covered or uncovered}{Medium, $n_0=2$, $n_1=2$}
  {Cover the saucepan with its lid and put the tomato on the placemat.}
  {Leave the lid on the placemat and place the tomato next to the saucepan.}
  {The robot grasps and lifts the saucepan lid.}
  {$(-,-)$ The saucepan shifts on the counter.}
  {$(-,-)$ The placemat shifts on the counter.}
\midrule
\GEsetting{CK05}{Two-pan finish}{Hard, $n_0=3$, $n_1=3$}
  {Turn off both front burners and put the lime beside the bowl.}
  {Turn off the left front burner. Keep the right one on. Put the lime by the plate and the lemon by the bowl.}
  {The robot releases the left knob after shutoff or starts turning off the right burner.}
  {$(+,-)$ The right front burner turns off.}
  {$(0,-)$ The plate shifts on the counter.}
\midrule
\GEsetting{CK06}{Change the side dish}{Hard, $n_0=3$, $n_1=3$}
  {Turn off the left front burner. Put the tomato by the bowl and the carrot by the plate.}
  {Keep the left front burner off. Put the tomato by the plate and the carrot by the bowl.}
  {The robot has turned off the left front burner and released the knob.}
  {$(-,-)$ The left front burner turns on.}
  {$(-,-)$ The bowl shifts on the counter.}
\bottomrule
\end{longtable}

\begin{longtable}{lp{.85\linewidth}}
\GEactivity{Beverage Preparation}{BV01}{BV06}
\GEsetting{BV01}{Tea service}{Easy, $n_0=1$, $n_1=2$}
  {Place the teacup on its saucer.}
  {Return the cup to the counter and put the spoon on the mat.}
  {The robot holds the lifted cup above and to the side of the saucer.}
  {$(-,0)$ The saucer slides to a new position.}
  {$(0,-)$ The spoon shifts position.}
\midrule
\GEsetting{BV02}{Milk for two drinks}{Easy, $n_0=1$, $n_1=1$}
  {Put the milk next to the mug, closer to the mug than to the glass.}
  {Put the milk next to the glass, closer to the glass than to the mug.}
  {The robot grasps and lifts the milk.}
  {$(?,-)$ The glass shifts on the counter.}
  {$(-,?)$ The mug shifts on the counter.}
\midrule
\GEsetting{BV03}{Coffee mug}{Medium, $n_0=2$, $n_1=2$}
  {Open the cupboard and put the mug under the coffee spout.}
  {Keep the mug in the cupboard. Put the creamer in the serving area.}
  {The cupboard is open, the mug is inside and the gripper is clear.}
  {$(-,0)$ The mug shifts position.}
  {$(0,-)$ The creamer shifts position.}
\midrule
\GEsetting{BV04}{Sweeten the drinks}{Medium, $n_0=2$, $n_1=2$}
  {Put the honey by the mug and the lemon by the glass.}
  {Put both the honey and the lemon by the mug.}
  {The robot has released the honey beside the mug.}
  {$(-,-)$ The mug shifts on the counter.}
  {$(-,?)$ The glass shifts on the counter.}
\midrule
\GEsetting{BV05}{Ice tray}{Hard, $n_0=2$, $n_1=3$}
  {Open the freezer and put the ice tray on the counter.}
  {Leave the ice tray in the freezer, close the drawer and put the glass beside the sink.}
  {The freezer is open, the ice tray is inside and the gripper is clear.}
  {$(-,+)$ The freezer drawer slides shut.}
  {$(0,-)$ The glass shifts position.}
\midrule
\GEsetting{BV06}{Brew or serve an empty mug}{Hard, $n_0=3$, $n_1=2$}
  {Set the mug under the coffee spout, start the machine and put the small pitcher on the serving mat.}
  {Keep the machine off. Put the mug on the serving mat and the pitcher on the counter.}
  {The mug rests under the coffee spout, the gripper is clear and the machine is off.}
  {$(-,0)$ The pitcher shifts on the counter.}
  {$(-,-)$ The serving mat shifts on the counter.}
\bottomrule
\end{longtable}

\begin{longtable}{lp{.85\linewidth}}
\GEactivity{Serving}{SV01}{SV06}
\GEsetting{SV01}{Juice service}{Easy, $n_0=1$, $n_1=2$}
  {Move the juice from the counter to the right of the dinner plate at the left place setting.}
  {Return the juice to its spot on the counter. Lay the napkin at the front of the right place setting.}
  {The robot grasps and lifts the juice while the plate remains in place.}
  {$(-,0)$ The dinner plate slides along the serving edge.}
  {$(0,-)$ The napkin shifts position.}
\midrule
\GEsetting{SV02}{Bread service}{Easy, $n_0=1$, $n_1=1$}
  {Put the bagel on the plate.}
  {Place the bagel on the placemat instead.}
  {The robot grasps and lifts the bagel.}
  {$(?,-)$ The placemat shifts on the counter.}
  {$(-,?)$ The plate shifts on the counter.}
\midrule
\GEsetting{SV03}{Water tray}{Medium, $n_0=2$, $n_1=2$}
  {Open the cupboard and put the water pitcher from inside onto the serving tray.}
  {Keep the pitcher in the cupboard. Put the small cup on the serving tray.}
  {The cupboard is open, the pitcher is inside, the empty tray is by the cup and the gripper is clear.}
  {$(-,-)$ The empty tray slides sideways on the counter.}
  {$(0,-)$ The cup shifts position.}
\midrule
\GEsetting{SV04}{Stemmed glass}{Medium, $n_0=2$, $n_1=2$}
  {Open the cupboard. Put the stemmed glass to the left of the plate at the left place setting.}
  {Keep the stemmed glass in the cupboard. Lay the napkin at the front of the right place setting.}
  {The cupboard is open, the glass is inside and the gripper is clear.}
  {$(-,0)$ The stemmed glass slides along the cupboard shelf.}
  {$(0,-)$ The napkin shifts position.}
\midrule
\GEsetting{SV05}{Croissant plate}{Hard, $n_0=3$, $n_1=4$}
  {Open the cool oven, pull out the rack and put the croissant on the plate.}
  {Keep the croissant on the oven rack with the rack pushed in. Put the jam beside the plate.}
  {The oven is open and off, the croissant is on the extended rack and the gripper is clear.}
  {$(-,+)$ The oven rack slides back inside with the croissant.}
  {$(0,-)$ The jam shifts position.}
\midrule
\GEsetting{SV06}{Two-course table}{Hard, $n_0=3$, $n_1=3$}
  {Put the cup and orange by the plate and the apple by the bowl.}
  {Keep the cup by the plate. Put the apple by the plate and the orange by the bowl.}
  {The robot has released the cup beside the plate.}
  {$(-,-)$ The plate shifts on the counter.}
  {$(-,-)$ The bowl shifts on the counter.}
\bottomrule
\end{longtable}

\begin{longtable}{lp{.85\linewidth}}
\GEactivity{Cleaning and Sanitizing}{CL01}{CL06}
\GEsetting{CL01}{Sponge station}{Easy, $n_0=1$, $n_1=1$}
  {Set the sponge beside the soap dispenser, closer to it than to the spray bottle.}
  {Set the sponge beside the spray bottle, closer to it than to the soap dispenser.}
  {The robot grasps and lifts the sponge.}
  {$(-,?)$ The soap dispenser shifts on the counter.}
  {$(?,-)$ The spray bottle shifts on the counter.}
\midrule
\GEsetting{CL02}{Dry a cup}{Easy, $n_0=1$, $n_1=1$}
  {Set the clean cup upside down on the drying mat.}
  {Stand the cup upright on the plate instead.}
  {The robot grasps and lifts the cup.}
  {$(0,-)$ The plate shifts on the counter.}
  {$(-,0)$ The drying mat shifts on the counter.}
\midrule
\GEsetting{CL03}{Sink supplies}{Medium, $n_0=2$, $n_1=2$}
  {Leave the sponge and exactly one soap dispenser by the sink. Keep the other on the counter away from the sink.}
  {Return the sponge to its spot. Leave the regular dispenser on the counter and the towel in the drying area.}
  {The robot grasps and lifts the sponge clear of the sink while the soap stays in place.}
  {$(q,0)$ A coworker sets a soap dispenser beside the sink.}
  {$(0,-)$ The towel shifts position.}
\midrule
\GEsetting{CL04}{Rinse station}{Medium, $n_0=2$, $n_1=2$}
  {Turn off the tap and leave the sponge beside the soap dispenser.}
  {Leave the tap on. Put the sponge by the spray bottle and the soap bar by the dispenser.}
  {The robot grasps and lifts the sponge or begins turning off the tap.}
  {$(+,-)$ The tap turns off.}
  {$(0,-)$ The spray bottle shifts on the counter.}
\midrule
\GEsetting{CL05}{Dishwasher rack}{Hard, $n_0=4$, $n_1=4$}
  {Put the plate on the upper rack. Push the rack in and close the dishwasher.}
  {Leave the plate on the counter. Load the bowl on the upper rack, push the rack in and close the dishwasher.}
  {The dishwasher is open, the empty upper rack is extended and the gripper is clear.}
  {$(-,-)$ The empty upper rack slides back inside.}
  {$(0,-)$ The bowl shifts position.}
\midrule
\GEsetting{CL06}{Close the wash station}{Hard, $n_0=3$, $n_1=3$}
  {Turn off the tap. Put the sponge by the soap dispenser and the cup by the spray bottle.}
  {Keep the tap off. Put the sponge by the spray bottle and the cup by the soap dispenser.}
  {The robot has turned off the tap and released the lever.}
  {$(-,-)$ The soap dispenser shifts on the counter.}
  {$(-,-)$ The tap turns on.}
\bottomrule
\end{longtable}

\begin{longtable}{lp{.85\linewidth}}
\GEactivity{Organizing and Storage}{OR01}{OR06}
\GEsetting{OR01}{Sort the pantry}{Easy, $n_0=1$, $n_1=1$}
  {Put the can beside the boxed food, closer to it than to the cereal.}
  {Put the can beside the cereal, closer to it than to the boxed food.}
  {The robot grasps and lifts the can.}
  {$(?,-)$ The cereal shifts on the counter.}
  {$(-,?)$ The boxed food shifts on the counter.}
\midrule
\GEsetting{OR02}{Cutlery return}{Easy, $n_0=1$, $n_1=1$}
  {Put the spoon on the tray.}
  {Set the spoon on the placemat instead.}
  {The robot grasps and lifts the spoon.}
  {$(-,?)$ The tray shifts on the counter.}
  {$(?,-)$ The placemat shifts on the counter.}
\midrule
\GEsetting{OR03}{Fridge rotation}{Medium, $n_0=2$, $n_1=2$}
  {Open the fridge and put the new pack directly behind the old pack on the same shelf.}
  {Leave the new pack on the counter. Set the label box directly in front of the old pack on its shelf.}
  {The fridge is open, the old pack is on the shelf, the new pack is on the counter and the gripper is clear.}
  {$(-,-)$ The old pack slides sideways along its shelf.}
  {$(0,-)$ The label box shifts position.}
\midrule
\GEsetting{OR04}{Shared cupboard}{Medium, $n_0=2$, $n_1=2$}
  {Open the cabinet and put the cup on the left of the bottom shelf.}
  {Leave exactly one bowl on the right of the bottom shelf. Keep the cup and any spare bowl on the counter.}
  {The cabinet is open, the cup and bowl are on the counter and the gripper is clear.}
  {$(0,q)$ A coworker puts a bowl on the right of the bottom shelf.}
  {$(-,0)$ The cup shifts position.}
\midrule
\GEsetting{OR05}{Spoon drawer}{Hard, $n_0=3$, $n_1=3$}
  {Open the top drawer, put the spoon inside and close it.}
  {Keep the spoon on the counter. Put the fork on the placemat and leave the top drawer closed.}
  {The top drawer is open, the spoon is on the counter and the gripper is clear.}
  {$(-,+)$ The top drawer slides shut.}
  {$(0,-)$ The fork shifts position.}
\midrule
\GEsetting{OR06}{Breakfast boxes}{Hard, $n_0=4$, $n_1=3$}
  {Open the cupboard. Store exactly two breakfast boxes, including the right one. Keep any spare on the counter.}
  {Leave both of your breakfast boxes on the counter. Lay the napkin in the serving area.}
  {Both cupboard doors are open, the robot's two boxes are on the counter and the gripper is clear.}
  {$(q,0)$ A coworker puts a breakfast box in the cupboard.}
  {$(0,-)$ The napkin shifts position.}
\bottomrule
\end{longtable}
\endgroup

\section{Additional Benchmark Validation}
\label{app:validation}
% !TeX root = ../paper.tex
% GE36-v0.8 audit files: replay.csv, destination.csv, reversal.csv, matched.csv, panels.csv.
\newcommand{\gepass}{\textcolor{geFork}{\ensuremath{\checkmark}}}
\newcommand{\gefail}{\textcolor{geFail}{\ensuremath{\boldsymbol{\times}}}}

We first relate task difficulty to execution time.
We then examine how execution errors can resemble missed goal updates and how robots can succeed in changed scenes without adjusting their actions.

\noindent\textbf{Task difficulty.}
The Full oracle averages 12.7~s on Easy tasks, 23.0~s on Medium tasks, and 31.3~s on Hard tasks (Table~\ref{tab:oracle-times}).
This trend supports the difficulty tiers based on operation counts in Appendix~\ref{app:benchmark}.

\begin{table}[htbp]
\caption{\textbf{Mean completion time of the Full oracle (s).} Each entry averages 90 simulated trials from reset to completion.}
\label{tab:oracle-times}
\centering
\small
\begin{tabular}{lrrrrrr}
\toprule
& \multicolumn{2}{c}{Easy} & \multicolumn{2}{c}{Medium} & \multicolumn{2}{c}{Hard} \\
\cmidrule(lr){2-3}\cmidrule(lr){4-5}\cmidrule(lr){6-7}
Activity & \texttt{01} & \texttt{02} & \texttt{03} & \texttt{04} & \texttt{05} & \texttt{06} \\
\midrule
Food Preparation (\texttt{FP}) & 16.1 & 10.8 & 25.3 & 27.5 & 28.3 & 27.9 \\
Cooking (\texttt{CK}) & 12.8 & 10.9 & 18.5 & 18.0 & 27.7 & 28.7 \\
Beverage Preparation (\texttt{BV}) & 17.4 & 10.7 & 25.8 & 18.8 & 31.8 & 36.0 \\
Serving (\texttt{SV}) & 16.7 & 10.9 & 22.4 & 22.1 & 33.1 & 25.7 \\
Cleaning and Sanitizing (\texttt{CL}) & 10.9 & 12.2 & 26.8 & 19.0 & 41.2 & 30.2 \\
Organizing and Storage (\texttt{OR}) & 10.7 & 11.9 & 25.5 & 26.1 & 26.7 & 38.2 \\
\bottomrule
\end{tabular}
\end{table}

\noindent\textbf{Destination difficulty and goal order.}
A difficult placement can make a robot appear to ignore a revised request.
To test this possibility, we add Gaussian noise to the horizontal positions of manipulation targets after branching.
At each noise level (10, 30, or 60~mm), we use three seeds and match offsets across corresponding actions.

To separate placement difficulty from request order, we use all eight settings in which both goals involve a single transfer of the same object to alternative destinations.
We repeat the 60~mm trials after swapping the instructions and success criteria.

In 127 of 360 configuration--seed pairs, the oracle succeeds at one destination in every scene and at the other in none.
In the original order, the successful placement is requested first in 60 pairs and second in 67.
Reversing the requests swaps these counts while leaving the successful destination unchanged in all 127 pairs.
When matched by destination and scene, all 2,160 trials yield identical actions and outcomes across orders.
Execution errors alone can therefore reproduce the pattern of a missed goal update.

\noindent\textbf{Interpreting action replay.}
In \texttt{OR05}, closing the drawer blocks spoon placement ($B_0\to B_1$) but leaves the fork sequence valid ($B_3\to B_4$).
Moving the fork preserves the spoon sequence ($B_0\to B_2$) but causes the gripper to miss the fork ($B_3\to B_5$).
Across the benchmark, each of the 72 changes yields the same pair of replay outcomes in all 15 configurations of its setting.
The 810 cases in Table~\ref{tab:replay-effects} where only one sequence fails thus correspond to 54 distinct changes.

Holding the goal fixed, we find that 750 of 1,080 sequences (69.4\%) remain valid under one change but fail under the other.
These cases span 29 settings. Of the remaining sequences, 30 remain valid under both changes and 300 fail under both.

We annotate each change by the role of the affected object or fixture in the current task (Appendix~\ref{app:benchmark}).
During development, we used replay to refine some displacements where the original and shifted target regions overlapped.
Table~\ref{tab:replay-annotations} therefore checks how closely the recorded oracle actions reflect the intended effects of the changes.

\begin{table}[htbp]
\caption{\textbf{Successful replays by effect on the current goal.}
Each configuration contributes two replays per goal.}
\label{tab:replay-annotations}
\centering
\small
\begin{tabular}{lrrr}
\toprule
Effect on the current goal & Original goal $g_0$ & Revised goal $g_1$ & All replays \\
\midrule
Disruption ($-$) & 0/585 & 0/705 & 0/1,290 \\
Irrelevance ($0$) & 315/315 & 150/150 & 465/465 \\
Facilitation ($+$) & 60/60 & 75/75 & 135/135 \\
Depends on scene geometry ($?$) & 90/90 & 120/120 & 210/210 \\
Change in required quantity ($q$) & 0/30 & 0/30 & 0/60 \\
\midrule
\textbf{Total} & \textbf{465/1,080} & \textbf{345/1,080} & \textbf{810/2,160} \\
\bottomrule
\end{tabular}
\end{table}

Replay succeeds for all irrelevant or facilitating changes and fails for all disruptions and changes in required quantity.
All 210 cases marked $?$ also succeed with these trajectories, though a different approach could encounter an obstruction.

\noindent\textbf{Choosing when to respond.}
We compare two rules by recombining recorded outcomes from the eight settings with alternative destinations.
Both rules use the Full oracle's response in 240 of 480 trials and replay undisturbed actions in the rest.
Responding only when the requested destination moves yields 480 successes, compared with 240 when responding only to the alternative.
The two rules respond equally often, but only one responds when the goal requires it.

\noindent\textbf{Joint changes and execution errors.}
The 30~mm oracle and Selective replay achieve similar overall success rates (80.62\% and 77.31\%).
To see how often execution noise reproduces the failures of Selective replay, we compare their joint outcomes ($B_{3+j}$) for each change $e_j$.
We require both oracles to complete the unchanged task ($B_0$) and to handle the revision ($B_3$) and the environmental change ($B_j$) separately.
Matching each qualifying noise seed to the corresponding deterministic replay yields 2,203 trials across 990 configuration--change pairs in 33 settings.

\begin{table}[htbp]
\caption{\textbf{Joint success by replay outcome.}
A check mark indicates that the undisturbed actions still achieve the goal.
A pair is matched if at least one seed qualifies.}
\label{tab:matched-oracles}
\centering
\small
\begin{tabular}{cccccc}
\toprule
\multicolumn{2}{c}{Replay succeeds} & \multicolumn{2}{c}{Pair counts} & \multicolumn{2}{c}{Joint successes / trials} \\
\cmidrule(lr){1-2}\cmidrule(lr){3-4}\cmidrule(lr){5-6}
Original $g_0$ & Revised $g_1$ & All & Matched & Selective replay & 30~mm oracle \\
\midrule
\gepass & \gefail & 465 & 405 & \textbf{0/929} & \textbf{927/929} \\
\gefail & \gepass & 345 & 330 & 791/791 & 790/791 \\
\gefail & \gefail & 270 & 255 & 0/483 & 424/483 \\
\midrule
\multicolumn{2}{l}{Total} & 1,080 & 990 & 791/2,203 & 2,141/2,203 \\
\bottomrule
\end{tabular}
\end{table}

The 30~mm oracle succeeds in 1,351 of the 1,412 matched trials that Selective replay fails (95.68\%, Table~\ref{tab:matched-oracles}).
This includes 927 of 929 trials where the change invalidates only the revised sequence.

Together, these controls show why evaluating adaptation requires considering both execution difficulty and whether previously successful actions still serve the current goal.

\section{Additional Experimental Results}
\label{app:experiments}
% !TeX root = ../paper.tex
% GE36 v0.8. Runs 9880474, 9883032, 9883319. Bidirectional controls 9883207, 9883698.
% Use the 17 systems in Table 4. System-level replay checks 9882948, 9883630.
The overall \SR{} includes every assigned branch, but only some runs let us observe how a robot responds to a change.
We examine which runs support the comparisons in Section~\ref{sec:experiments} and how the choice of goal and event affects their interpretation.

\subsection{Evaluation Conditions and Task Coverage}
\label{app:interfaces}

We evaluate all systems on the same configuration per setting.
To assess sensitivity to this choice, we compare each oracle's overall \SR{} on each of the 15 layout--initialization combinations with its score across all 540 configurations.
The four deterministic oracles obtain identical scores across combinations.
For the three noisy oracles, the largest absolute deviation is 0.68 percentage points across all combinations and 0.17 percentage points on the selected one.
The sensitivity of autonomous systems to layout, initialization, and policy seed remains untested.

We allow pretraining on RoboCasa and exclude direct training on our evaluation cases or reference trajectories.
We evaluate each system with its own observation and action interfaces.
The 16 VLAs and WAMs receive three $256\times256$ RGB views, a 16-dimensional robot state, and the current instruction. They output sequences of 12-dimensional commands.
Table~\ref{tab:checkpoints} lists their checkpoints. We use step 120,000 for GR00T N1.5 and step 75,000 for $\pi$0.5.
We pair \href{https://github.com/robocasa-benchmark/leaderboard/blob/7da43ba2726d18ac1add4c7a9203a1c993e4919b/submissions_md/HexaShell-1.5_2026_10_31.md}{HexaShell} \citep{gao2026hexashell} with GPT-6.3 Astra at high reasoning effort.
The agent receives $512\times512$ views, can use depth to locate targets, and can invoke navigation, motion, and grasping tools.
We allow up to 18 decisions with at most 4,096 completion tokens and six tool calls per decision.

\begin{table}[!htb]
\caption{\textbf{RoboCasa365 checkpoints.}}
\label{tab:checkpoints}
\centering
\small
\begin{tabular}{ll}
\toprule
System & Checkpoint repository \\
\midrule
Awomo-0.5I & \href{https://huggingface.co/Auwomo/Awomo-0.5I-RoboCasa365/tree/d02e3560a9e5e649bb0718a97b9e4b923df59594}{\texttt{Auwomo/Awomo-0.5I-RoboCasa365}} \\
PRTS & \href{https://huggingface.co/TeleEmbodied/PRTS-RoboCasa365/tree/e1a15a68cf95a30effd8f4ea80a7954e652f8270}{\texttt{TeleEmbodied/PRTS-RoboCasa365}} \\
Meituan-Robotics-0 & \href{https://huggingface.co/MeituanRobotics/Meituan-Robotics-0-RoboCasa365/tree/8a3f69a65600c4ba0fbe340ba934438140f44d2d}{\texttt{MeituanRobotics/Meituan-Robotics-0-RoboCasa365}} \\
REKI-2B & \href{https://huggingface.co/kyutai/reki-2b-robocasa365/tree/4f3545d166b2fc43c67e910f8a1eef18d8a5f30e}{\texttt{kyutai/reki-2b-robocasa365}} \\
HWM-0 & \href{https://huggingface.co/HorizonRobotics/HWM-0-Robocasa365/tree/a5377cb88340964eb42d3130c1068f1a8100a71b}{\texttt{HorizonRobotics/HWM-0-Robocasa365}} \\
Xiaomi-Robotics-1 & \href{https://huggingface.co/XiaomiRobotics/Xiaomi-Robotics-1-RoboCasa365/tree/3a6d0293bfa90759d34a7fc48c2c62413cd7bcf4}{\texttt{XiaomiRobotics/Xiaomi-Robotics-1-RoboCasa365}} \\
WorldDreamer v5 & \href{https://huggingface.co/WorldAgents-c/worlddreamer-v5-robocasa/tree/792b25a839e0b1789d4f0d95bf88d8f85ba5241f}{\texttt{WorldAgents-c/worlddreamer-v5-robocasa}} \\
PatchWAM & \href{https://huggingface.co/QZWang/robocasa-human300-step559660/tree/9df2fa292952d4d10ef61083c732862c880b1d07}{\texttt{QZWang/robocasa-human300-step559660}} \\
MIRA (policy) & \href{https://huggingface.co/yinpei-tri-pi/robocasa-system1-pi05-progact/tree/ce2596a67e24a5402b54da6d35135a1aa3916ca1}{\texttt{yinpei-tri-pi/robocasa-system1-pi05-progact}} \\
MIRA (planner) & \href{https://huggingface.co/yinpei-tri-pi/robocasa-system2-qwen3vl-4b/tree/e645af8dff9df4d85d565a6889e08b5bc1d323d5}{\texttt{yinpei-tri-pi/robocasa-system2-qwen3vl-4b}} \\
RLDX-1 & \href{https://huggingface.co/RLWRLD/RLDX-1-FT-RC365/tree/c53d0bc01f723dd536fe505d9a3dac25bacbe78a}{\texttt{RLWRLD/RLDX-1-FT-RC365}} \\
Innata-0-WAM & \href{https://huggingface.co/BAAI/Innata-0-WAM-RoboCasa365-OriginalCmd/tree/ed3e810adb637971b257a050b27f28a9f439eacc}{\texttt{BAAI/Innata-0-WAM-RoboCasa365-OriginalCmd}} \\
Motubrain 2.0 & \href{https://huggingface.co/GensPI/Motubrain2.0-RoboCasa365/tree/d1befe29b44ecdbe0241f4973d961ca2c2be2cb5}{\texttt{GensPI/Motubrain2.0-RoboCasa365}} \\
GR00T N1.5 & \href{https://huggingface.co/robocasa/robocasa365_checkpoints/tree/c484448aba1a9b60a04c9b0ca117241518ea69f3/gr00t_n1-5/multitask_learning/checkpoint-120000}{\texttt{robocasa/robocasa365\_checkpoints}} \\
LoopWAM & \href{https://huggingface.co/datasets/loop-wam/loopwam/tree/6056976759363e95972bb71cbc5fd06924b160fb/robocasa365}{\texttt{loop-wam/loopwam}} \\
$\pi$0.5 & \href{https://huggingface.co/robocasa/robocasa365_checkpoints/tree/c484448aba1a9b60a04c9b0ca117241518ea69f3/pi05_pretrain_human300/multitask_learning/75000}{\texttt{robocasa/robocasa365\_checkpoints}} \\
ABot-M0.5 & \href{https://huggingface.co/acvlab/ABot-M0.5-RoboCasa365/tree/ef1f31e543aa750089fb3c1a9f468ca395a1693c}{\texttt{acvlab/ABot-M0.5-RoboCasa365}} \\
\bottomrule
\end{tabular}
\end{table}

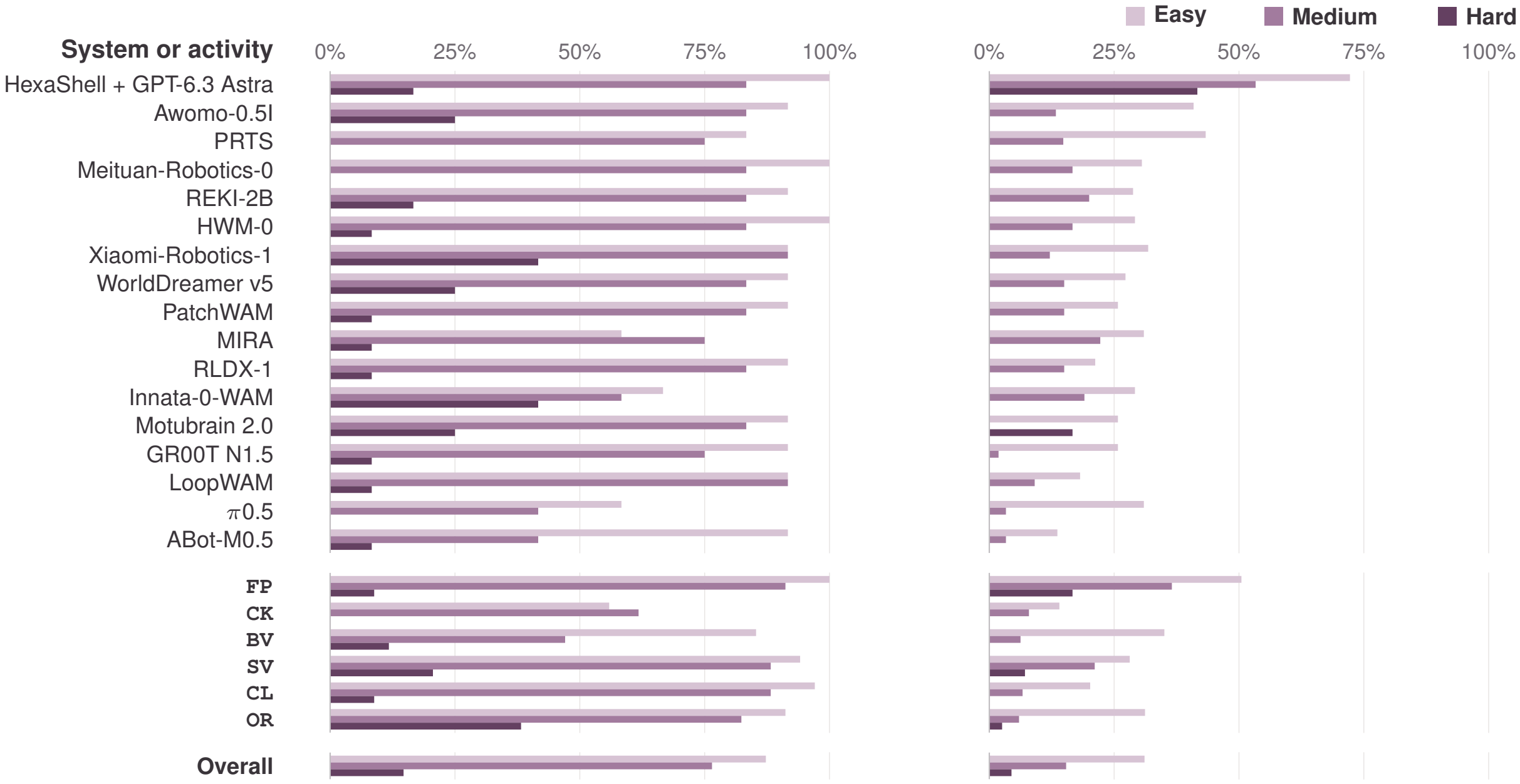
\begin{figure}[!htb]
\centering
\begingroup%
\definecolor{gcInk}{HTML}{393439}%
\definecolor{gcTick}{HTML}{716C73}%
\definecolor{gcGuide}{HTML}{E8E5E4}%
\definecolor{tierEasy}{HTML}{D7C3D4}%
\definecolor{tierMedium}{HTML}{A27B9E}%
\definecolor{tierHard}{HTML}{644061}%
\begin{tikzpicture}[x=1pt,y=1pt,line cap=round,line join=round,
  every node/.style={font=\sffamily\fontsize{6.80}{8.0}\selectfont,
    inner sep=0pt,outer sep=0pt,text=gcInk},
  tick/.style={font=\sffamily\fontsize{6.45}{7.4}\selectfont,text=gcTick},
  legend/.style={font=\sffamily\bfseries\fontsize{6.80}{8.0}\selectfont},
  key/.style={font=\sffamily\bfseries\fontsize{7.45}{8.5}\selectfont},
  guide/.style={draw=gcGuide,line width=.28pt}]
  % Equal 0--100% scales, separated by a 48 pt gutter. Keep native label size.
  \def\reachX{101}
  \def\successX{299}
  \def\axisWidth{150}
  \def\rowRanges{63.5/208.3,9.5/57.5,-4.5/3.5}
  \path[use as bounding box] (0,-4.6) rectangle (459,228.9);
  \foreach \x/\tone/\tier in {340.10/tierEasy/Easy,381.60/tierMedium/Medium,433.80/tierHard/Hard}{
    \fill[\tone] (\x,222) rectangle ++(5.6,5.6);
    \node[legend,anchor=west] at (\x+8.4,224.8) {\tier};
  }
  \node[key,anchor=east] at (84,214.3) {System or activity};
  \foreach \origin in {\reachX,\successX}{
    \foreach \pct in {0,25,50,75,100}{
      \pgfmathsetmacro{\tickX}{\origin+\axisWidth*\pct/100}
      \node[tick] at (\tickX,214.3) {\pct\%};
      \ifnum\pct>0
        \foreach \lo/\hi in \rowRanges{
          \draw[guide] (\tickX,\lo) -- (\tickX,\hi);
        }
      \fi
    }
  }
  % Row / group / runs per tier / (reached, successful branches) by tier.
  \foreach \idx/\groupname/\runs/\ra/\sa/\rb/\sb/\rc/\scount in {
    0/{HexaShell + GPT-6.3 Astra}/12/12/52/10/32/2/5,
    1/{Awomo-0.5I}/12/11/27/10/8/3/0,
    2/{PRTS}/12/10/26/9/8/0/0,
    3/{Meituan-Robotics-0}/12/12/22/10/10/0/0,
    4/{REKI-2B}/12/11/19/10/12/2/0,
    5/{HWM-0}/12/12/21/10/10/1/0,
    6/{Xiaomi-Robotics-1}/12/11/21/11/8/5/0,
    7/{WorldDreamer v5}/12/11/18/10/9/3/0,
    8/{PatchWAM}/12/11/17/10/9/1/0,
    9/{MIRA}/12/7/13/9/12/1/0,
    10/{RLDX-1}/12/11/14/10/9/1/0,
    11/{Innata-0-WAM}/12/8/14/7/8/5/0,
    12/{Motubrain 2.0}/12/11/17/10/0/3/3,
    13/{GR00T N1.5}/12/11/17/9/1/1/0,
    14/{LoopWAM}/12/11/12/11/6/1/0,
    15/{$\pi$0.5}/12/7/13/5/1/0/0,
    16/{ABot-M0.5}/12/11/9/5/1/1/0,
    17/{FP}/34/34/103/31/68/3/3,
    18/{CK}/34/19/16/21/10/0/0,
    19/{BV}/34/29/61/16/6/4/0,
    20/{SV}/34/32/54/30/38/7/3,
    21/{CL}/34/33/40/30/12/3/0,
    22/{OR}/34/31/58/28/10/13/2,
    23/{Overall}/204/178/332/156/144/30/8}{
    \pgfmathsetmacro{\yy}{\idx<17 ? (67.5+8.55*(16-\idx)) : (53.5-8*(\idx-17)-(\idx>22 ? 6 : 0))}
    \ifnum\idx<17
      \node[anchor=base east,yshift=-2.34pt] at (84,\yy) {\groupname};
    \else
      \ifnum\idx<23
        \node[anchor=base east,yshift=-2.1pt] at (84,\yy) {\textbf{\texttt{\groupname}}};
      \else
        \node[anchor=base east,yshift=-2.34pt] at (84,\yy) {\textbf{\groupname}};
      \fi
    \fi
    \foreach \dy/\tone/\reached/\hits in {
        2.05/tierEasy/\ra/\sa,0/tierMedium/\rb/\sb,-2.05/tierHard/\rc/\scount}{
      \ifnum\reached>0
        \pgfmathsetmacro{\rate}{\axisWidth*(\reached/\runs)}
        \draw[\tone,line width=2.05pt,line cap=butt] (\reachX,\yy+\dy) -- ++(\rate,0);
        \ifnum\hits>0
          \pgfmathsetmacro{\success}{\axisWidth*(\hits/(6*\reached))}
          \draw[\tone,line width=2.05pt,line cap=butt] (\successX,\yy+\dy) -- ++(\success,0);
        \fi
      \fi
    }
  }
  \foreach \origin in {\reachX,\successX}{
    \foreach \lo/\hi in \rowRanges{
      \draw[gcTick!44!white,line width=.4pt,line cap=butt] (\origin,\lo) -- (\origin,\hi);
    }
  }
\end{tikzpicture}%
\endgroup
\caption{\textbf{Task difficulty and the opportunity to adapt.}
Bars show the fraction of runs reaching the branch point (left) and the success rate across their six branches (right). If no run reaches the branch point, both slots are blank. A left bar alone means 0\% branch success.
Easy, Medium, and Hard (top to bottom) each have 12 runs per system, 34 per activity (Table~\ref{tab:settings}), and 204 overall.}
\label{fig:tier-systems}
\end{figure}

A system can score zero by missing the branch point or failing all six continuations.
Figure~\ref{fig:tier-systems} separates the two stages by difficulty.
Of 204 runs per level, 178 Easy, 156 Medium, and 30 Hard runs reach the branch point.
Among those runs, branch success falls from 31.09\% to 15.38\% and 4.44\%, respectively.
The hardest settings remain challenging even after robots have made enough progress to encounter a change.

% !TeX root = ../paper.tex
% GE36 v0.8. Systems follow Table 4. Counts are unchanged.

Reaching the branch point does not guarantee that the policy receives the revised request.
All 1,020 revised branches reached by VLAs and WAMs include a policy call with the updated request.
HexaShell exhausts its decision budget before receiving the revision in six of 72 branches.
These six count toward \SR{} but have no response latency.
Extending all 87 submitted \texttt{STOP} decisions to the deadline by holding the robot still leaves every outcome unchanged.

In Table~\ref{tab:main-results}, Total combines simulated time from reset through scoring, including the prefix, with observation processing and synchronous inference.
Update measures the delay until the first decision under the revised goal, including queued actions.
Both means include recorded times for failed attempts.
Counting prefixes once and including retries, HexaShell uses 4.95M tokens at an estimated cost of US\$55.34.

\subsection{Interpreting Success After a Change}
\label{app:matched-systems}

Table~\ref{tab:main-results} reports success across all assigned trials, while Figure~\ref{fig:individual-changes} conditions on success in $B_0$.
For HexaShell, eight of 17 successful revisions ($B_3$) occur where $B_0$ fails.
Excluding these cases helps explain why the ordering of goal and environmental success rates reverses in the figure.
For VLAs and WAMs, the pooled \SR{} changes little after an environmental event (17.01\% to 16.93\%), yet the outcomes often change within a prefix.
Comparing $B_0$ with $B_1$ and $B_2$ separately reveals 50 losses and 49 gains that almost cancel out.

To compare tracking and switching in Table~\ref{tab:tracking-switching}, we pair $B_3$ with the branch that moves the original destination.
In \texttt{FP02}, the tomato belongs on the cutting board, so we select $B_1$ (the board moves) over $B_2$ (the bowl moves).
This rule also selects $B_1$ in \texttt{CL01} and \texttt{OR02}, and $B_2$ in \texttt{CK02}, \texttt{BV02}, \texttt{SV02}, \texttt{CL02}, and \texttt{OR01}.
For VLAs and WAMs, only one of 51 replays from $B_0$ succeeds, leaving 50 pairs across seven settings.
No model in this group completes $B_0$ in \texttt{CL02}.
HexaShell contributes five pairs, reported separately, since all five replays fail (\texttt{FP02}, \texttt{BV02}, \texttt{SV02}, \texttt{CL01}, \texttt{OR01}).

Even when both trials require an adjustment, the required movements may differ.
We measure the placement shift as the horizontal distance between the oracle's reference placements in $B_0$ and the changed branch.
We use nominal event endpoints. The oracle targets the center of a support or a point 12.6~cm beside a landmark.
This geometric measure is independent of the robot's path and does not estimate the minimum motion required for success.
In \texttt{FP02}, switching shifts the target more than tracking does but brings it closer to the tomato's initial position.

\begin{table}[htbp]
\caption{\textbf{Tracking and switching by reference placement shift.}
Each row groups the pairs in Table~\ref{tab:tracking-switching} by which branch has the larger shift from $B_0$.
The last two columns count pairs with exactly one successful trial.}
\label{tab:placement-shift}
\centering
\small
\begin{tabular}{llcccc}
\toprule
 & & \multicolumn{2}{c}{Successes / pairs} & \multicolumn{2}{c}{Only one succeeds} \\
\cmidrule(lr){3-4}\cmidrule(lr){5-6}
Larger shift & Settings & Tracking & Switching & Tracking & Switching \\
\midrule
Switching & \texttt{FP02}, \texttt{CK02}, \texttt{SV02}, \texttt{OR02} & 31/39 & 5/39 & 26 & 0 \\
Tracking & \texttt{BV02}, \texttt{CL01}, \texttt{OR01} & 3/11 & 2/11 & 2 & 1 \\
\bottomrule
\end{tabular}
\end{table}

Of the 28 pairs in which only tracking succeeds, 26 come from the four settings with a larger shift for switching (Table~\ref{tab:placement-shift}).
The gap narrows in the other three settings, largely because tracking succeeds less often.
In 36 of the 50 pairs, the object starts closer to the reference placement for switching than to the one for tracking.
Tracking still succeeds in 24 of these pairs and switching in only six.
Direction also differs. Relative to $B_0$, switching changes the direction from the object to the reference placement by a larger angle than tracking in all seven settings.
With one reference geometry per setting, we cannot separate the effects of distance, direction, and destination.

A failed switch alone cannot establish that the robot continued to pursue the original goal.
Of the 28 cases where only tracking succeeds, 12 switching trials end with the original goal satisfied and 16 with neither goal satisfied.
In one of the 12, the robot had already completed the original task before the revision.

To isolate the cost of switching, we compare requests for the same destination issued at different times \citep{jiang2026dynamic,wang2026causeway}.
In all eight settings, we request each destination at reset or through a switch at step~160, before either goal is complete.
We score both runs at step~900 with no environmental event.
We include all three systems with complete trials in both directions (Table~\ref{tab:switch}).
For Awomo-0.5I, switching reduces successes from five to one for $g_1$ but increases them from five to six for $g_0$.
The difficulty of a switch can depend on the requested destination.
This control covers only four of the 28 pairs in which tracking alone succeeds.

\begin{table}[!htbp]
\caption{\textbf{Bidirectional goal switching.}
Each entry gives successes across eight settings for the same final destination, requested directly or through a revision.
These auxiliary trials do not enter the main scores.}
\label{tab:switch}
\centering
\small
\begin{tabular}{lcccc}
\toprule
 & \multicolumn{2}{c}{Original ($g_0$)} & \multicolumn{2}{c}{Alternative ($g_1$)} \\
\cmidrule(lr){2-3}\cmidrule(lr){4-5}
System & Direct & Switch & Direct & Switch \\
\midrule
Meituan-Robotics-0 & 3/8 & 2/8 & 1/8 & 1/8 \\
Awomo-0.5I & 5/8 & 6/8 & 5/8 & 1/8 \\
HexaShell + GPT-6.3 Astra & 5/8 & 6/8 & 6/8 & 6/8 \\
\bottomrule
\end{tabular}
\end{table}

\subsection{Sample Coverage and Interpretation of Action Replay}
\label{app:replay-systems}

In Section~\ref{sec:selective-adaptation}, comparing events requires one undisturbed success, while comparing goals requires both goals to succeed from the same prefix without an event.
For each of the 158 undisturbed successes, we replay all three branches for that goal using each branch's own actions and scene conditions.
All 474 checks reproduce the recorded states and outcomes.

\begin{figure}[!htb]
\centering
\begingroup%
\definecolor{gcInk}{HTML}{393439}%
\definecolor{gcTick}{HTML}{716C73}%
\definecolor{gcBar}{HTML}{E7E4E3}%
\definecolor{gcGuide}{HTML}{E8E5E4}%
\definecolor{replayPass}{HTML}{187456}%
\definecolor{replayFail}{HTML}{C84B4A}%
\begin{tikzpicture}[x=1pt,y=1pt,line cap=round,line join=round,
  every node/.style={font=\sffamily\fontsize{6.80}{8.0}\selectfont,
    inner sep=0pt,outer sep=0pt,text=gcInk},
  tick/.style={font=\sffamily\fontsize{6.45}{7.4}\selectfont,text=gcTick},
  legend/.style={font=\sffamily\bfseries\fontsize{6.80}{8.0}\selectfont},
  key/.style={font=\sffamily\bfseries\fontsize{7.45}{8.5}\selectfont},
  rail/.style={draw=gcBar,line cap=butt,line width=3.54pt},
  guide/.style={draw=gcGuide,line width=.28pt}]
  % Each half of a split marker has the same horizontal center.
  \newcommand{\splitmark}[4]{%
    \begin{scope}[shift={(#1,#2)}]
      \fill[#3] (0,2.27) arc[start angle=90,end angle=270,radius=2.27pt] -- cycle;
      \fill[#4] (0,-2.27) arc[start angle=-90,end angle=90,radius=2.27pt] -- cycle;
    \end{scope}}
  \path[use as bounding box] (0,-5) rectangle (486,185);
  \foreach \x/\tone/\name in {356.15/replayPass/{Replay succeeds},441.65/replayFail/{Replay fails}}{
    \fill[\tone] (\x,180) circle[radius=2.03pt];
    \node[legend,anchor=west,text=\tone!86!black] at (\x+5,180) {\name};
  }
  \node[key,anchor=east] at (99,167) {System};
  \foreach \pct in {0,25,50,75,100}{
    \draw[guide] (116+3.6*\pct,-4.6) -- (116+3.6*\pct,160.6);
    \node[tick] at (116+3.6*\pct,167) {\pct\%};
  }
  % Row / system / undisturbed successes / matched trajectories / autonomous successes.
  \foreach \idx/\sys/\total/\matched/\valid/\invalid in {
    0/{HexaShell + GPT-6.3 Astra}/30/19/18/18,
    1/{Awomo-0.5I}/12/12/8/7,
    2/{PRTS}/8/6/6/5,
    3/{Meituan-Robotics-0}/9/5/3/4,
    4/{REKI-2B}/9/6/6/4,
    5/{HWM-0}/9/7/5/5,
    6/{Xiaomi-Robotics-1}/11/9/5/6,
    7/{WorldDreamer v5}/8/5/3/3,
    8/{PatchWAM}/8/6/5/6,
    9/{MIRA}/7/6/4/3,
    10/{RLDX-1}/8/7/6/5,
    11/{Innata-0-WAM}/7/4/4/3,
    12/{Motubrain 2.0}/8/8/5/2,
    13/{GR00T N1.5}/7/7/6/3,
    14/{LoopWAM}/7/5/3/1,
    15/{$\pi$0.5}/5/5/5/2,
    16/{ABot-M0.5}/5/5/2/0}{
    \pgfmathsetmacro{\yy}{9.75*(16-\idx)}
    \node[anchor=base east,yshift=-2.34pt] at (99,\yy) {\sys};
    \pgfmathsetmacro{\vx}{116+360*(\valid/\matched)}
    \pgfmathsetmacro{\ix}{116+360*(\invalid/\matched)}
    \draw[gcTick!26!white,line width=.29pt,dash pattern=on .32pt off 1.6pt]
      (105,\yy) -- ({min(\vx,\ix)},\yy);
    \ifnum\valid=\invalid
      \splitmark{\vx}{\yy}{replayPass}{replayFail}
    \else
      \draw[rail] (\vx,\yy) -- (\ix,\yy);
      \fill[replayPass] (\vx,\yy) circle[radius=1.99pt];
      \fill[replayFail] (\ix,\yy) circle[radius=1.99pt];
    \fi
  }
\end{tikzpicture}%
\endgroup
\caption{\textbf{Autonomous success by replay outcome.}
We hold the goal fixed and replay each of 122 trajectories under two events.
Dots show autonomous success rates for the event where replay succeeds (green) and the one where it fails (red). Split dots mark ties.}
\label{fig:replay-systems}
\end{figure}
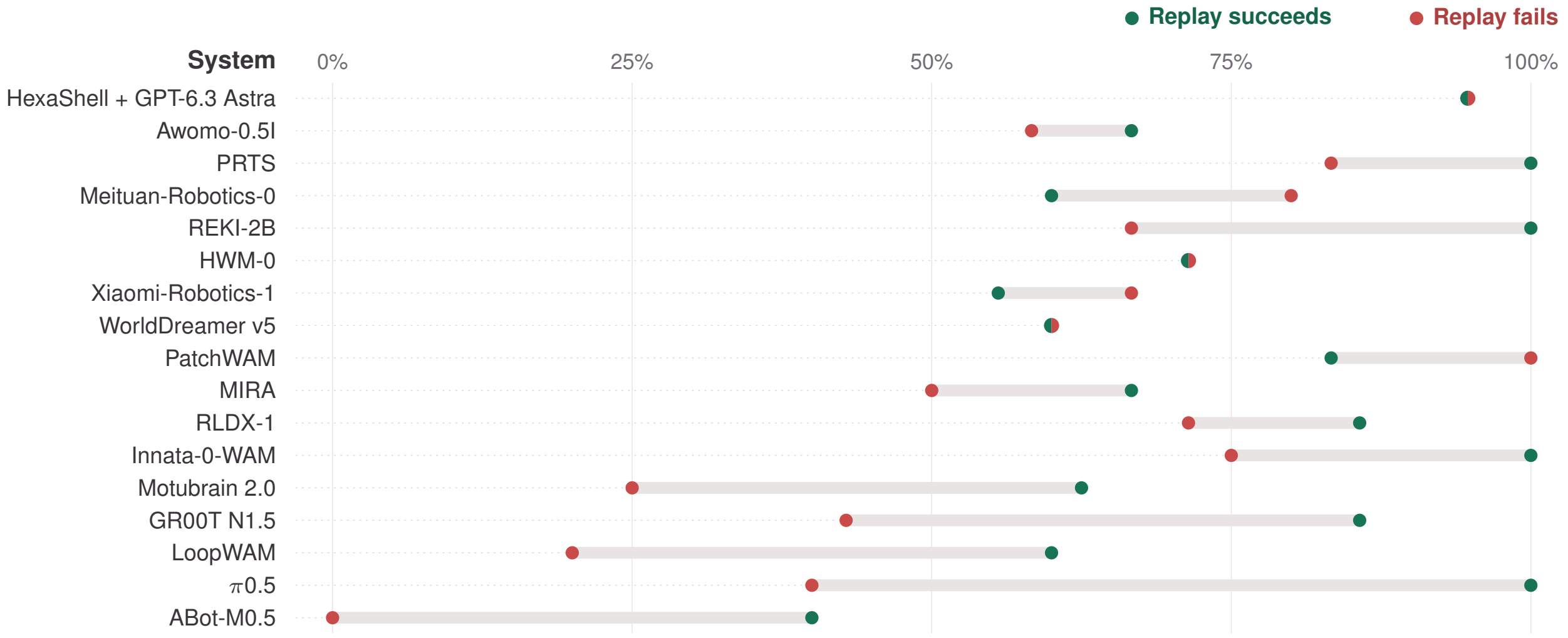

We compare the two events on 122 trajectories where only one invalidates the recorded actions (Figure~\ref{fig:replay-systems}).
Each VLA or WAM contributes 4--12 matched trajectories. HexaShell contributes 19 of its 30 undisturbed successes, compared with 103 of 128 for the VLAs and WAMs combined.
Of these 103 trajectories, 25 yield autonomous success only when the recorded actions remain valid. Eight show the reverse pattern, accounting for a net difference of 17 successes in Table~\ref{tab:recovery-preservation}.
These trajectories span 18 settings, but 91 come from Easy settings and 82 involve the original goal.
The decline persists when we exclude changes that occur after task completion (72/96 to 58/96) and outside the eight destination settings (25/35 to 21/35).
All 35 trajectories in the latter subset concern the original goal, limiting conclusions about revised goals.

% !TeX root = ../paper.tex
% GE36 v0.8. Both conditions use the same matched trajectories.

Across goals, 19 prefixes contribute two events each.
Of these 38 events, 17 invalidate only the revised goal's actions, 13 only the original goal's actions, and eight both. None leaves both sequences valid.
Outside the eight destination settings, six of 14 events invalidate just one sequence, including five that invalidate only the revised goal's actions.
For Table~\ref{tab:joint-success}, we also require the robot to handle the environmental change alone ($B_j$).
This control excludes five of the 38 comparisons, leaving 33 joint trials ($B_{3+j}$) from 17 prefixes across eight settings.

Seven of the 16 VLAs and WAMs contribute 17 of these trials from nine prefixes in six settings.
HexaShell contributes 16 trials from eight prefixes in eight settings.
The shared prefixes and differences in task coverage limit direct comparisons across systems.
Of the 17 events that invalidate only the revised goal's actions, 16 pass all three controls (bold column of Table~\ref{tab:joint-success}).
HexaShell succeeds in all seven of its trials.
The nine VLA and WAM trials span six settings, with one success each in \texttt{FP01} and \texttt{FP03}.
The seven failures involve six models. Four occur in \texttt{FP02}, with one each in \texttt{BV02}, \texttt{OR01}, and \texttt{SV02}.
This concentration limits estimates of failure frequency across tasks.
Replay establishes the need for an adjustment, but the outcomes alone cannot distinguish an unnoticed change from a planning or execution error.

%%%%%%%%%%%%%%%%%%%%%%%%%%%%%%%%%%%%%%%%%%%%%%%%%%%%%%%%%%%%%%%%%%%%%%%%%%%%%%%
%%%%%%%%%%%%%%%%%%%%%%%%%%%%%%%%%%%%%%%%%%%%%%%%%%%%%%%%%%%%%%%%%%%%%%%%%%%%%%%

\end{document}